\documentclass[10pt,twocolumn,letterpaper]{article}
\PassOptionsToPackage{table}{xcolor} %

\usepackage[pagenumbers]{cvpr} %

\PassOptionsToPackage{pagebackref,breaklinks,colorlinks}{hyperref}

\usepackage[table, dvipsnames]{xcolor}
\usepackage{amsfonts}
\usepackage{amsmath}
\usepackage{bbm}
\usepackage{bm}
\usepackage{booktabs}
\usepackage{caption}
\usepackage{comment}
\usepackage{diagbox}
\usepackage{graphicx}
\usepackage{multirow}
\usepackage{wrapfig}
\usepackage{xspace}

\usepackage[accsupp]{axessibility}
\usepackage{caption}
\usepackage{orcidlink}

\usepackage{cuted} %

\usepackage{currfile} %

\usepackage{titletoc}
\titlecontents{section}[0em]{\addvspace{0.3em}\bfseries}{\thecontentslabel\hspace{1em}}{}{\hfill\contentspage}
\titlecontents{subsection}[1.2em]{}{\thecontentslabel\hspace{1em}}{}{\titlerule*[0.6pc]{.}\contentspage}

\usepackage{caption} %

\newcommand{\rom}[1]{\uppercase\expandafter{\romannumeral #1\relax}}

\definecolor{swm2draft}{rgb}{0.208, 0.565, 0.953}
\newcommand{\xdraft}{\textcolor{blue}{\tilde{\boldsymbol{x}}_\mathrm{ref}}}
\newcommand{\zdraft}{\textcolor{blue}{\tilde{\boldsymbol{z}}_\mathrm{ref}}}
\newcommand{\cdraft}{\textcolor{blue}{\tilde{\boldsymbol{c}}_\mathrm{ref}}}

\makeatletter
\renewcommand{\paragraph}{%
  \@startsection{paragraph}{4}%
    {\z@}{-0.5em}{-0.5em}%
    {\normalfont\normalsize\itshape}%
}
\makeatother

\makeatletter
\renewcommand\subsubsection{\@startsection{subsubsection}{3}{\z@}%
                       {-8\p@ \@plus -4\p@ \@minus -4\p@}%
                       {2\p@}%
                       {\normalfont\normalsize\bfseries\boldmath}}
\makeatother

\AtEndPreamble{%
    \crefname{equation}{Eqn.}{Eqns.}
    \Crefname{equation}{Equation}{Equations}
    \creflabelformat{equation}{#2#1#3}
}

\newcommand{\cb}{{\boldsymbol{c}}}
\newcommand{\db}{{\boldsymbol{d}}}

\newcommand{\xb}{{\boldsymbol{x}}}

\newcommand{\zb}{{\boldsymbol{z}}}

\newcommand{\kb}{{\boldsymbol{k}}}

\newcommand{\Dc}{{\mathcal{D}}}
\newcommand{\Ec}{{\mathcal{E}}}

\newcommand{\Sc}{{\mathcal{S}}}

\definecolor{cvprblue}{rgb}{0.21,0.49,0.74}
\usepackage{hyperref}
\hypersetup{allcolors=cvprblue}

\def\confName{CVPR}
\def\confYear{2027}

\title{
Seoul World Model 2: 
Agentic Simulation of a Real City from Ground to Sky
}

\author{%
Geon Yeong Park$^{1}$\quad Gayoung Lee$^{2}$\quad Jungho Lee$^{2}$\quad
Minhyeok Heo$^{3}$\quad Minkyung Kwon$^{1}$\\
Hyunwook Choi$^{1}$\quad Junho Kim$^{2}$\quad Jong Chul Ye$^{1}$\quad
Sujung Kim$^{3}$\quad Jin-Hwa Kim$^{2,4}$\\[0.5em]
{\normalsize $^{1}$KAIST AI\quad $^{2}$NAVER AI Lab\quad
$^{3}$NAVER LABS\quad $^{4}$SNU AIIS}\\[0.4em]
{\normalsize Project page: \href{https://seoul-world-model-2.github.io}{\textcolor[HTML]{D94D91}{https://seoul-world-model-2.github.io}}}
}

\begin{document}

\twocolumn[{%
\renewcommand\twocolumn[1][]{#1}%
\maketitle
\begin{center}
    \centering
    \vspace{-0.8cm}
    \captionsetup{type=figure}
    \includegraphics[width=\textwidth]{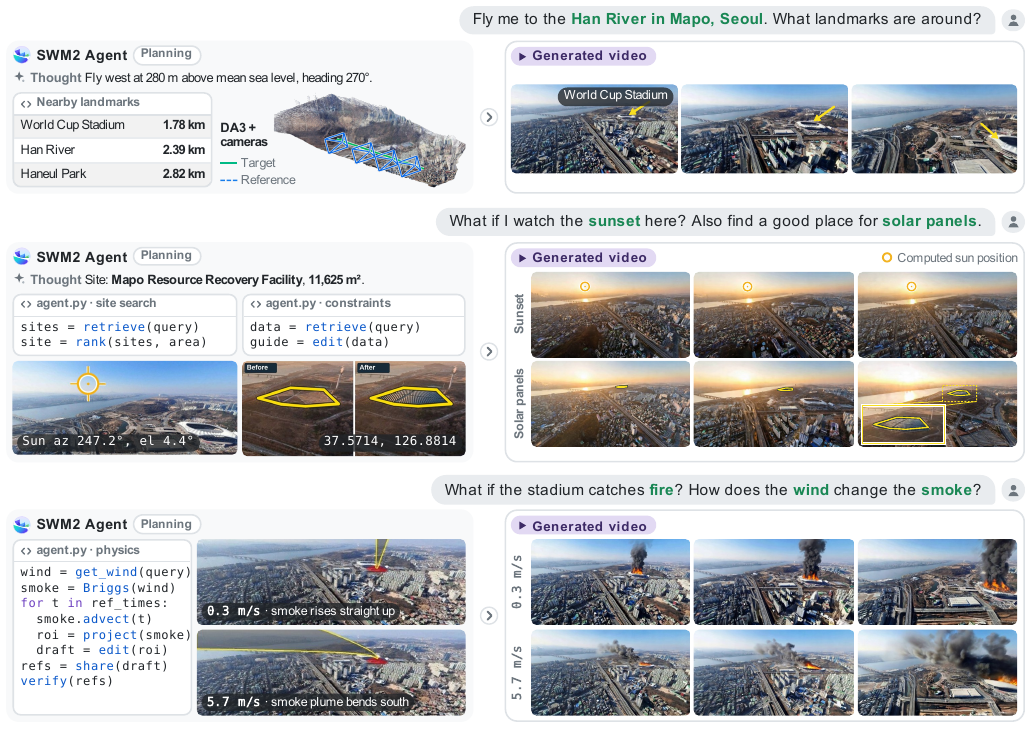}
    \vspace{-0.7cm}
    \captionof{figure}{\textbf{SWM2 turns follow-up questions about a real city into grounded video simulations.}
    A user asks three successive questions at the Han River in Mapo, Seoul.
    For each, the SWM2 Agent plans from city records and physical models (left), and the world model generates the video (right).
    The agent finds nearby landmarks and routes the camera over a DA3~\cite{lin2025depth} reconstruction (top), computes the sun position and selects a roof for solar panels (middle), and models the smoke plume of a stadium fire under two wind speeds before editing it into simulation drafts (bottom).
    Arrows, circles, and outlines on the frames are annotations, not generated content.
    }
    \label{fig:teaser}
\end{center}%
}]
\begin{abstract}
Simulating a hypothetical scenario in a real city requires more than rendering it: one must determine what the scenario implies at that location, and where and from what height to observe it.
A flood spreading across a district is best seen from above; a tree falling onto a street, from the ground.
A recent real-city world model, Seoul World Model (SWM1), renders long-range videos across Seoul from retrieved street-view images, but it leaves these decisions to user-specified text prompts and camera paths, and it observes the city only from street level.
To mitigate these limitations, we present Seoul World Model 2 (SWM2), an agentic world simulator that makes these decisions from a natural-language query and observes the city from street level to aerial views.
Its agentic workflow derives scenario constraints from terrain, building, and other geospatial records, and plans a camera route at the altitude the scenario calls for.
It then edits the retrieved references into a \emph{simulation draft} that shows the scenario's extent and progression while preserving the surrounding cityscape, and the world model synthesizes the dynamics between these states.
To observe the city from above, we synthesize flight videos from sparse aerial panoramas.
The world model is trained jointly on aerial and street-level videos, with camera motion normalized to a shared scale so that the same camera control applies at both altitudes.
SWM2 reduces street-level FVD by 27.3$\%$ and aerial camera error by $65.9\%$ relative to SWM1. It also achieves the best simulation performance among the evaluated video world models and video editing models.
\end{abstract}

\section{Introduction}
\label{sec:intro}

World models predict how environments evolve in response to an agent's actions~\cite{ha2018world}. Recent advances in video generation render these predictions as realistic visual observations~\cite{agarwal2025cosmos}. Despite this progress, video world models often generate fully hallucinated environments without grounding them in specific real-world locations. We instead consider constructing world models grounded in a real metropolis, anchoring generated observations to its geometry and appearance. This grounding unlocks novel downstream applications, ranging from urban planning and disaster simulation to autonomous driving experiments.

Seoul World Model (SWM1)~\cite{seo2026grounding} takes a first step toward this goal: it conditions autoregressive video generation on retrieved street-view photographs and their geometric reprojections, enabling long-range exploration of real streets along user-specified camera trajectories.
SWM1 is thus a capable city-scale \textit{renderer}, but its use as a \textit{simulator} of hypothetical scenarios, a core function of world models, remains largely unexplored.
Simulating a scenario at a real location requires deciding what the scenario implies there, and where and from what height to observe it; SWM1 leaves all of these decisions to the user.

We identify four requirements that SWM1 does not meet.
\textit{Geospatial grounding}: a query such as ``What if rain falls at 90\,mm/h in this district?'' should be resolved with terrain elevation and building geometry, not hallucinated from text.
\textit{Scenario controllability}: localized events such as ``a tree on the left falls during a typhoon'' are often not rendered, plausibly because text conflicts with retrieved references depicting normal conditions.
\textit{Intuitive interaction}: users should be able to ask where an event matters, \eg, ``Which areas of Seoul are most vulnerable to earthquakes?'', instead of specifying camera trajectories.
\textit{Multi-scale coverage}: district-wide events like floods are best observed from above, but SWM1 stays at street level.

To address these challenges, we introduce \textbf{Seoul World Model 2} (SWM2), an agentic world simulator grounded in a city database spanning street-level and aerial imagery (\cref{fig:teaser}).
SWM2 advances along two axes.

\begin{figure*}[t]
    \centering
    \includegraphics[width=\textwidth]{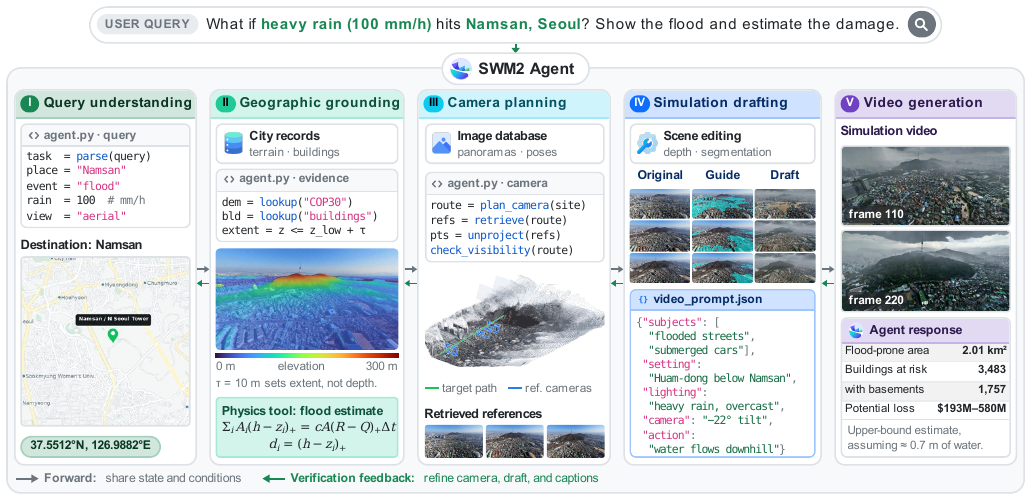}
    \par\vspace{-0.2cm}
    \caption{\textbf{SWM2 turns a natural-language request into grounded conditions for video simulation.}
    In the Namsan flood example, the agent parses the request (\rom{1}), grounds the event in retrieved city evidence and records (\rom{2}), plans a camera route with reference views (\rom{3}), edits the references into simulation drafts guided by projected regions (\rom{4}), and generates the video from the drafts and aligned captions (\rom{5}).
    The modules share a \texttt{SceneState} (gray arrows), and verification feedback revises the camera, draft, and captions (green arrows).
    Full agent responses are provided in \cref{sec:suppl_more}.
    Map data \copyright~OpenStreetMap contributors.
    }
    \vspace{-0.4cm}
    \label{fig:agent}
\end{figure*}

\textit{(1) Agentic simulation: from instruction to grounded scenario.}
An agentic workflow (\cref{fig:agent}) addresses the first three requirements: it interprets the query, retrieves geospatial evidence, derives scenario constraints, and plans camera routes.
Our key idea is the \textit{simulation draft}: instead of describing the scenario only in text, the agent edits retrieved references to show its extent and progression, guided by constraints projected into each view, while preserving the surrounding cityscape.
Text and references then agree, and the world model synthesizes dynamics between draft states.

\textit{(2) Multi-scale world model: from street to sky.}
To observe the city from above, we synthesize aerial flight videos from sparse aerial panoramas with a geometry-conditioned interpolator, and train a single model on street and aerial videos.
Because the two domains differ greatly in metric scale, we normalize camera motion to a shared scale so that the same camera control applies at both altitudes.

Experiments show that a single SWM2 model improves street-level video quality over SWM1, reducing FVD from 511.80 to 372.15, and extends camera-controlled generation to aerial views, where it reduces camera error by 65.9\% relative to SWM1 and achieves the best FID and FVD among the compared world models (\cref{tab:multidomain}).
On 66 urban scenarios, SWM2 raises scenario success from 31.8\% (SWM1 with text-only scenario conditioning) to 83.3\% while preserving the surrounding scene, even though the world model is never trained on simulation videos. Our contributions can be summarized as follows:
\begin{itemize}
    \item We propose an \textbf{end-to-end agentic workflow} that plans and generates simulations, improving scenario controllability through aligned simulation drafts and captions.
    \item We switch from image RAG to \textbf{multimodal RAG} that combines imagery, city records, and physical reasoning to ground simulations in real urban conditions.
    \item We develop a \textbf{multi-scale video world model} with geometry-conditioned data synthesis and unified camera conditioning for generation from ground to sky.
\end{itemize}

\section{Related work}
\label{sec:related}

\noindent\textbf{Geometry-aware video generative models.}
Video generators control camera motion through embeddings~\cite{wang2024motionctrl,he2025cameractrl}, action tokens~\cite{agarwal2026cosmos3}, or geometric reprojections and view memories~\cite{ren2025gen3c,shen2026lyra}.
SWM1~\cite{seo2026grounding} instead retrieves real captures along the trajectory, anchoring long videos to the observed city.
SWM2 turns retrieval into a new control channel by editing references into simulation drafts, serving as visual prompts~\cite{wiedemer2025video} for the world model.

\noindent\textbf{World model.}
Interactive and driving world models generate explorable environments or ego-vehicle videos from actions and text~\cite{deepmind2025genie3,liao2026editworld,hu2023gaia,gao2024vista}.
Closer to our setting, models grounded in real cities through map layouts~\cite{deng2024streetscapes} or retrieved imagery~\cite{chou2026cityrag,seo2026grounding} remain at street level.
SWM2 instead covers a real metropolis from street to aerial views in one model and expresses events through simulation drafts.

\noindent\textbf{Agentic world model.}
Recent work couples LLM agents with world simulators, letting agents author worlds or act within them~\cite{chen2026code,chi2026agentgarten,huang2026programmable}.
Closer to reality, ChatSim~\cite{wei2024editable} edits reconstructed drives through collaborating agents, while video-to-video methods restyle recorded footage~\cite{alhaija2025cosmos,geyer2024tokenflow}; both stay within the captured clip.
SWM2 instead reasons over city records and physical constraints, plans new routes through captured views, and drafts events for the world model to simulate.
Further discussion is in \cref{sec:suppl_related}.

\section{Seoul World Model 2}
\label{sec:method}

SWM2 builds on SWM1 and adds geospatial reasoning, finer simulation control, intuitive interaction, and multi-scale coverage. We first review SWM1 (\cref{sec:prelim}), then introduce our agentic simulation workflow (\cref{sec:agent}), and present the data pipeline and model design (\cref{sec:multi-domain}).

\subsection{Preliminaries}
\label{sec:prelim}

SWM1 generates videos grounded in a real city autoregressively through retrieval-augmented conditioning on a user-specified starting location, camera trajectory, and text prompt.
Each training sample is a video chunk with its conditions, represented as follows:

\begin{equation}
\label{eq:training_tuple}
    \Sc = ( \kb, \cb, \xb_\mathrm{ref}, \kb_\mathrm{ref}, \db_\mathrm{ref}, \xb ),
\end{equation}
where $\kb$ denotes the target camera poses and intrinsics, $\cb$ is the chunk caption, $\xb_\mathrm{ref}$ contains nearby reference images retrieved from a geo-indexed database (street-view panoramas in SWM1), $\kb_\mathrm{ref}$ and $\db_\mathrm{ref}$ are their camera parameters and depth maps, and $\xb$ is the $N$-frame target video.
SWM1 is built upon a pretrained DiT~\cite{peebles2023scalable, agarwal2026cosmos3} that operates on latents of a 3D VAE with encoder $\Ec$ and decoder $\Dc$.
Chunks are generated autoregressively, and we write the chunk index $i$ only when referring to a chunk other than the current one.
With $\zb_\mathrm{ref} = \Ec(\xb_\mathrm{ref})$ and history latents $\zb_\mathrm{hist} = \Ec(\hat{\xb}^{i-1}_{N-H+1:N})$ from the last $H$ frames of the previous chunk output $\hat{\xb}^{i-1} = \Dc(\hat{\zb}^{i-1})$, where $\xb_{a:b}$ denotes frames $a$ through $b$, SWM1 samples chunk $i$ as follows:

\begin{equation}
    \hat{\zb} \sim p_\theta(\zb \mid
    \kb, \cb, \zb_\mathrm{ref}, \zb_\mathrm{hist}).
    \label{eq:chunk_generation}
\end{equation}

References provide geometric grounding through channel-wise concatenation of latents warped with $\db_\mathrm{ref}$ and $\kb_\mathrm{ref}$, and semantic grounding through self-attention over reference tokens, while virtual lookahead sinks stabilize long-horizon generation.
SWM1 is trained with teacher forcing~\cite{williams1989learning} and self-forcing~\cite{huang2026self}.
SWM2 keeps these components, together with the cross-temporal pairing and intermittent freeze-frame interpolation of SWM1~\cite{seo2026grounding}.

\subsection{Agentic urban simulator}
\label{sec:agent}
Controlling a scenario through the caption $\cb$ alone is limited, because a modified caption may conflict with unmodified references $\zb_\mathrm{ref}$ that depict normal conditions, and users must spell out how the events unfold.
We therefore introduce an agentic workflow that plans the simulation from a short instruction (\cref{fig:agent}).
Its key idea is the \textit{simulation draft} $\xdraft$, retrieved references that the agent edits, guided by geospatial evidence and physical reasoning, to show the location, extent, and progression of the change while preserving the surrounding cityscape.
The draft fixes how the scene looks at discrete stages of the event, so an aligned caption $\cdraft$ describes the motion and timing between these stages without contradicting them.
We substitute both into \cref{eq:chunk_generation} and sample each chunk as follows:
\begin{equation}
    \hat{\zb} \sim p_\theta(\zb \mid
    \kb, \cdraft, \zdraft, \zb_\mathrm{hist}),
    \qquad \zdraft = \Ec(\xdraft).
    \label{eq:sim_generation}
\end{equation}

The workflow comprises five modules that exchange results through a persistent, structured \texttt{SceneState} containing scenario constraints, retrieved evidence, routes, references, and simulation drafts (\cref{sec:suppl_agent_execution}).
Modules reuse or revise these results upon downstream feedback.

\paragraph{Module \rom{1}: Query understanding.}
The agent interprets the query and identifies the required outputs and modules.
Modules can be skipped, reordered, or revisited according to task requirements, supplied inputs, and intermediate feedback (\cref{tab:activation}).

\begin{table}[t]
    \centering
    \caption{\textbf{Examples of task-dependent module activation.} Columns \rom{1}--\rom{5} are the five workflow modules, query understanding (\rom{1}, \cref{sec:suppl_agent_execution}), geographic grounding (\rom{2}, \cref{sec:suppl_agent_camera,sec:suppl_agent_constraints}), camera planning (\rom{3}, \cref{sec:suppl_agent_camera}), simulation drafting (\rom{4}, \cref{sec:suppl_agent_drafting,sec:suppl_agent_checks}), and video generation (\rom{5}, \cref{sec:suppl_agent_conditioning}).}
    \label{tab:activation}
    \begingroup
    \small
    \setlength{\tabcolsep}{2.5pt}
    \renewcommand{\arraystretch}{1.15}
    \newcommand{\modrun}{\textcolor{green!45!black}{\ensuremath{\bullet}}}
    \newcommand{\modgiven}{\textcolor{blue!55!black}{\ensuremath{\circ}}}
    \newcommand{\modoff}{\textcolor{black!35}{--}}
    \begin{tabular*}{\columnwidth}{@{\extracolsep{\fill}}l>{\raggedright\arraybackslash}p{0.50\columnwidth}ccccc@{}}
        \toprule
        Category & Example query & \rom{1} & \rom{2} & \rom{3} & \rom{4} & \rom{5} \\
        \midrule
        Answer & ``Which building is tallest?'' & \modrun & \modrun & \modoff & \modoff & \modoff \\
        Explore & ``Go to nearby landmarks.'' & \modrun & \modrun & \modrun & \modoff & \modrun \\
        Simulate & ``Show an overpass collapse.'' & \modrun & \modrun & \modrun & \modrun & \modrun \\
        Simulate & ``What if this street floods?'' & \modrun & \modrun & \modgiven & \modrun & \modrun \\
        \bottomrule
    \end{tabular*}
    \par\vspace{3pt}
    \modrun\ Run \quad
    \modgiven\ Skip/reduce \quad
    \modoff\ Not needed
    \endgroup
    \vspace{-0.5cm}
\end{table}

\paragraph{Module \rom{2}: Geographic grounding.}
Retrieved images anchor the appearance and geometry of a location but cannot support reasoning about hypothetical outcomes.
We therefore move from image retrieval-augmented generation (RAG) to \textit{multimodal RAG}, which adds terrain elevation, building records, road networks, and map attributes (\cref{tab:scenario_evidence}).
The agent uses this evidence to select sites and routes and to derive physical constraints for the scenario (\cref{sec:suppl_agent_constraints}).

\paragraph{Module \rom{3}: Camera planning.}
The agent validates a supplied route or searches the street-level or aerial panorama graph for a camera trajectory that keeps the event visible and stays covered by nearby references, which it selects for drafting and generation (\cref{sec:suppl_agent_camera}).
Later modules can retime the trajectory, \eg, to stop upon witnessing accidents.

\begin{figure}[t!]
    \centering
    \includegraphics[width=\linewidth]{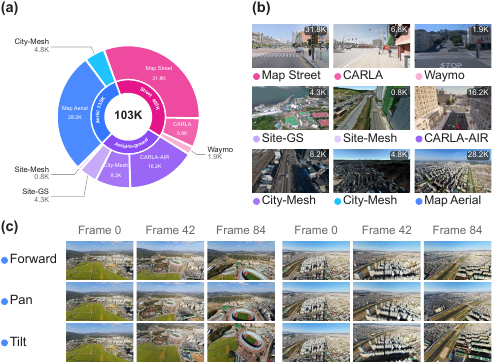}
    \par\vspace{-0.2cm}
    \caption{\textbf{Multi-domain training data.} (a) Dataset composition. (b) Samples from each source. (c) Motion-view decoupling varies camera orientation along the same flight path (\cref{sec:suppl_data}).}
    \vspace{-0.4cm}
    \label{fig:dataset_overview}
\end{figure}

\paragraph{Module \rom{4}: Simulation drafting.}
The agent converts selected references into \textit{simulation drafts} \(\xdraft\) that depict the physical changes while preserving the surrounding cityscape. Using retrieved evidence and physical constraints, it constructs a shared 3D event plan specifying targets, spatial extent, and temporal stages. Physical calculations determine affected regions, which are projected into each reference as \textit{simulation guides}, such as flood-extent masks (\cref{fig:agent}). The shared plan determines what each reference should show at its viewpoint, keeping event location and progression consistent across references. An image editing foundation model~\cite{deepmind2025gemini3image,qwen2026image} follows these guides and agent instructions to produce the drafts.

While drafts depict discrete moments, the intervening dynamics require explicit temporal evolution. The agent therefore constructs a \textit{simulation caption} $\cdraft$: a structured JSON description of event evolution. The caption divides the video into temporal segments defined by scenes or major changes, detailing the timing, interactions, and transitions within each segment. Thus the video world model combines its strong dynamic prior and RAG capability to generate continuous motion and grounded interactions, not merely `interpolating' reference drafts as keyframes (\cref{fig:simul_bench}d). Verification failures trigger re-editing or revisions to site selection and camera planning (\cref{sec:suppl_agent_drafting,sec:suppl_agent_checks}). The next section describes the video world model used in Module \rom{5}.

\begin{figure*}[t]
    \centering
    \includegraphics[width=\textwidth]{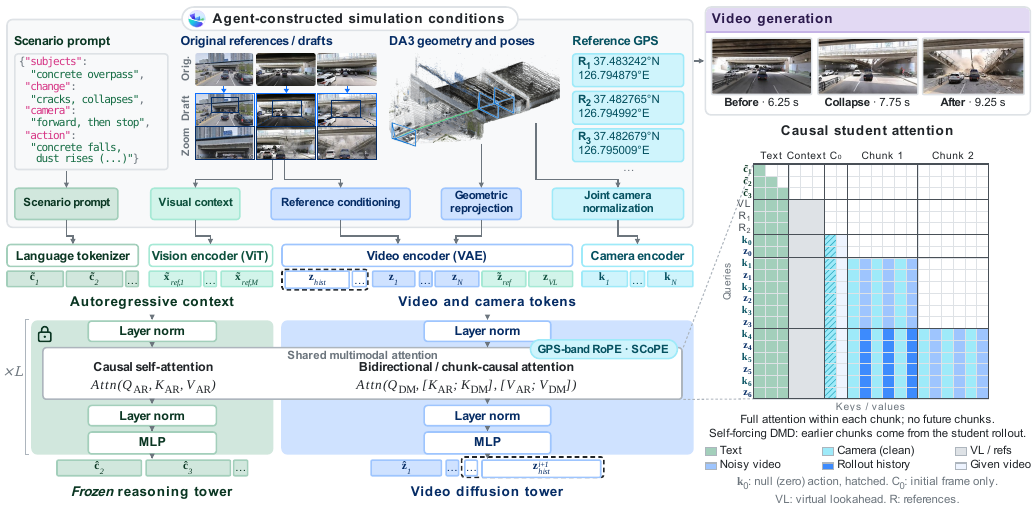}
    \par\vspace{-0.2cm}
    \caption{\textbf{SWM2 couples a frozen reasoning tower and a video diffusion tower through shared multimodal attention.}
    The aligned caption, visual context, reference images with their geometric reprojections, and normalized camera actions, each carrying a height channel $\eta$ (\cref{eq:camera_height}), enter through separate encoders; dashed boxes mark history latents from the previous chunk.
    GPS-band RoPE and SCoPE encode where each reference lies relative to the target.
    The right panel shows the attention mask of the few-step causal student (\cref{sec:distill}), which attends to the current and earlier chunks but not to future ones and, under SF-DMD, takes earlier chunks from its own rollout.
    }
    \vspace{-0.4cm}
    \label{fig:model}
\end{figure*}

\subsection{Video world model}
\label{sec:multi-domain}

The world model must render aerial, street-level, and transitional views with precise camera control and faithful text conditioning.
We build on Cosmos~3~\cite{agarwal2026cosmos3}, whose modality-specific encoders feed a shared Mixture-of-Transformers backbone, and describe its training data and model design.

\subsubsection{Training dataset} 
\label{sec:a_data}
\cref{fig:dataset_overview} summarizes the overall dataset composition.

\noindent\textbf{Real-world panorama data.}
We collect 1.26M street-level and georeferenced aerial panoramas covering major urban areas of Seoul, provided by a local map service provider with permission for research purposes, and follow the preprocessing pipeline of SWM1, including de-identification.
Following SWM1, we interpolate consecutive panoramas along a route into target videos and pair them with nearby references and geometry (\cref{eq:training_tuple}).
Yet aerial panorama grids lack this road-guided ordering, so we construct virtual flight paths and viewing directions over them.
Even so, the street-trained interpolator struggles with uneven keyframe spacing, aerial turns, and viewing-direction changes.

\noindent\textbf{Geometry-conditioned interpolation.}
We therefore build a \textit{geometry-conditioned interpolator} on Cosmos~3 that generates in-between frames along the planned camera path.
It conditions on the camera pose of each in-between frame and on the keyframes reprojected into that pose with their depths.
We inject these reprojection correspondences into the generator's attention and interleave clean keyframe latents into the video latent sequence.
Because aerial videos are scarce, we train it on camera-annotated videos of general scenes, driving, and simulated drone flights~\cite{ling2024dl3dv,sun2020scalability,geyer2020a2d2,li2025sekai}.
During training, we randomly drop keyframes and shift their timing to handle irregular keyframe spacing.
At inference, we allocate in-between frames in proportion to the GPS distance between consecutive keyframes, keeping the camera speed uniform.

\noindent\textbf{Motion-view decoupling.}
Because each keyframe is a 360$^\circ$ panorama, it can be rendered in any viewing direction, so the camera path and the viewing direction can be chosen independently.
Along each path, we render clips that look forward, pan sideways, or tilt downward (\cref{fig:dataset_overview}c), so the model learns rotation separately from translation (\cref{sec:suppl_interp}).

\noindent\textbf{Filtering and annotation.}
We filter synthesized clips with motion-compensated DINOv2 feature residuals~\cite{oquab2023dinov2} and generate structured JSON captions $\cb$ with a VLM~\cite{team2026gemma}.
Most aerial references lack the cross-temporal pairing of street data, so we augment their appearance photometrically while preserving scene geometry (\cref{sec:suppl_filter}).

\noindent\textbf{Synthetic data.}
High-resolution aerial photographs are captured at sparse locations, which limits the camera motion that interpolation alone can produce.
To address this limitation, we combine (i) open-source simulation (CARLA-AIR~\cite{zeng2026carla}) with (ii) renderings of reconstructed real cities (\cref{fig:dataset_overview}).
The reconstructions are based on public 3D data from the Seoul Metropolitan Government~\cite{molit2026vworld} and were provided by a local map service provider with permission for research purposes.
These scenes let us design trajectories that vary path, speed, altitude, and gaze, including aerial-to-ground descents (details in \cref{sec:suppl_synthetic_alike}).

\begin{figure*}[t]
    \centering
    \includegraphics[width=\textwidth]{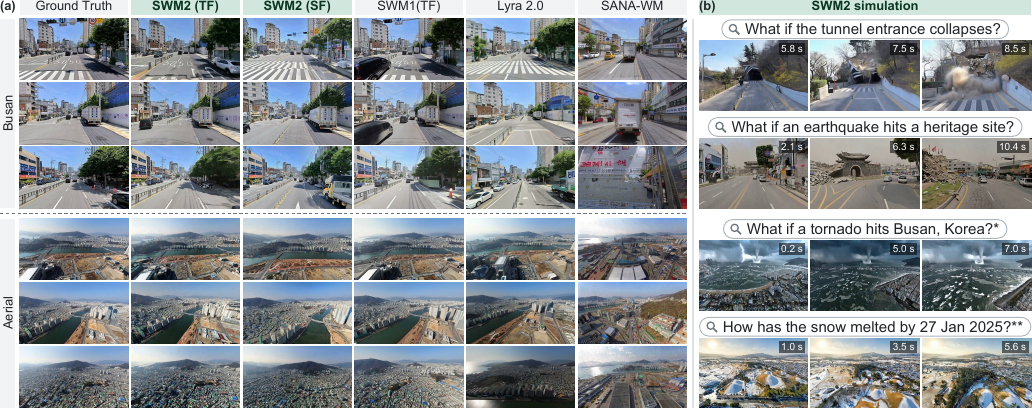}
    \vspace{-0.55cm}
    \caption{\textbf{Street and aerial video generation and simulation.} (\textbf{a}) SWM2 follows the requested camera trajectory while retaining the geometry and appearance of the retrieved city scene (\cref{tab:multidomain}). (\textbf{b}) Our end-to-end agentic workflow plans and generates urban simulations from scenario queries. ${}^{*}$Inspired by Typhoon Hinnamnor's 2022 impact on Busan, South Korea. 
    ${}^{**}$Assuming a heavy snowfall in Gyeongju, South Korea, the agent reasons where snow remains by computing the sunlight each slope receives. More qualitative results are in \cref{sec:suppl_more}.}
    \label{fig:main_qual}
    \vspace{-0.25cm}
\end{figure*}

\subsubsection{Model architecture}
\label{sec:a_model}
\Cref{fig:model} summarizes the architecture and the causal attention pattern for few-step generation.
We improve both pathways that control the camera, implicit camera conditioning and explicit geometry warping.

\paragraph{Implicit camera conditioning.}
Aerial warping becomes unreliable when references are distant or missing at intermediate altitudes, yet SWM1 depends heavily on warping (\cref{fig:fvd}).
We therefore feed the camera motion of each frame through the action projection of Cosmos~3, reusing its pretrained motion prior.
As street and aerial steps differ by over an order of magnitude, \textit{joint camera normalization} maps the per-axis translation $\delta$ (meters per 0.1\,s) of both domains to $\bar\delta$ and appends a height channel $\eta$ to each camera action in \cref{fig:model} as follows:
\vspace{-0.3cm}
\begin{align}
\bar\delta &= \operatorname{sign}(\delta)\, \alpha \log\!\Big(1 + \frac{1.35\,|\delta|}{\alpha}\Big), \label{eq:camera_translation}\\
\eta &= \frac{1}{2} \log \frac{\max(\mathrm{AGL}, 1\,\mathrm{m})}{2.5\,\mathrm{m}}, \label{eq:camera_height}
\end{align}
where AGL is the altitude above ground level.
$\bar\delta$ stays near-linear for street-level steps, matching the Cosmos~3 prior, and turns logarithmic for larger aerial steps, with $\alpha = 3$ setting the scale of this transition.
The height channel $\eta$ supplies the altitude that translations alone do not reveal (\cref{sec:suppl_camera}).
To place references without pixel-level warping, we introduce \textit{GPS-band RoPE}. Each reference token gets the temporal index of the target frame nearest to it in euclidean space, shifted by a fixed offset $d$. References thus lie in a separate temporal band with offset $d$, yet still know when along the trajectory each reference corresponds to.
SCoPE~\cite{yin2026scope} further tells the DiT which camera ray each reference patch lies on: it adds patch-wise ray embeddings to queries and keys after RoPE~\cite{su2024roformer}. These lightweight per-layer projections replace SWM1's convolutional camera encoder with minimal modifications on pretrained DiT.

\paragraph{Joint geometry warping.}
Warping lifts each reference pixel to 3D with its depth and intrinsics and reprojects it into the target view, so the reference depths and the reference and target extrinsics must share one coordinate frame and scale.
SWM1~\cite{seo2026grounding} estimates the depths and extrinsics of each chunk's targets and references jointly with DA3~\cite{lin2025depth}, so they share DA3's own frame.
For demo trajectories without target videos, SWM1 derives the target extrinsics from the references, with positions from GPS and pitch and roll copied from the nearest reference.
This ad hoc approximation suits street-level driving but not the aerial training trajectories we derive in the same way.
Instead, we define the target extrinsics in the \textit{real-world frame} of the capture metadata and map the joint DA3 estimates into it with a Sim(3) transformation~\cite{umeyama1991least} fitted to the reference positions and rotations, with outlying references dropped (\cref{sec:suppl_warp}).

\paragraph{Simulation caption.}
We freeze the reasoning tower of Cosmos~3 to retain its text reasoning and condition it on the aligned caption $\cdraft$ (\cref{sec:agent}), while providing the simulation draft of a key event moment as visual context.

\subsubsection{Causal few-step distillation}
\label{sec:distill}
For the few-step autoregressive long-video model, we follow Causal-Forcing++~\cite{zhao2026causal} in four stages with on-the-fly perturbations that emulate inference-time errors (\cref{sec:suppl_train}):
(i) Bidirectional teacher forcing (TF) for 11K iterations with Resampling-Forcing history degradation~\cite{guo2025end}, (ii) Causal TF for 1.5K iterations with Helios~\cite{yuan2026helios} frame-aware corruption, (iii) TF-dCM: a discrete consistency-model distillation~\cite{song2023consistency} of (ii), and (iv) Self-forcing (SF) DMD~\cite{huang2026self}. The final student generates a 12-frame chunk in 4 steps at 17\,fps for the Cosmos3-Nano backbone on a single H100.
\vspace{-0.3cm}

\begin{table*}[t]
\begingroup
\definecolor{BenchGain}{RGB}{0,119,78}
\definecolor{BenchLoss}{RGB}{186,45,45}
\definecolor{BenchRow}{RGB}{235,247,239}
\newcommand{\benchcell}[2]{\makebox[0.65em]{}#1\makebox[0.65em][r]{#2}}
\newcommand{\benchbetter}{\textcolor{BenchGain}{\ensuremath{\scriptscriptstyle\blacktriangle}}}
\newcommand{\benchworse}{\textcolor{BenchLoss}{\ensuremath{\scriptscriptstyle\blacktriangledown}}}
\centering
\small
\setlength{\tabcolsep}{3pt}
\renewcommand{\arraystretch}{1.08}
\caption{\textbf{Street and aerial video generation.} Street scores average Busan and Ann Arbor; masked metrics exclude transient objects. Street results for Yume~1.5 through FantasyWorld are taken from SWM1~\cite{seo2026grounding}. Aerial image metrics use held-out real keyframes. \benchbetter{} / \benchworse{} mark improvements / regressions relative to SWM1 under the same setting. \textbf{Bold} and \underline{underline} mark the best and second-best scores.}
\vspace{-0.3cm}
\label{tab:multidomain}
\resizebox{\linewidth}{!}{%
\begin{tabular}{@{}lccccccc@{\hspace{10pt}}ccccccc@{}}
\toprule
& \multicolumn{7}{c}{Street domain} & \multicolumn{7}{c}{Aerial domain} \\
\cmidrule(lr){2-8}\cmidrule(l){9-15}
Method & FID $\downarrow$ & FVD $\downarrow$ & Img.Q. $\uparrow$ & CamErr $\downarrow$ & mPSNR $\uparrow$ & mLPIPS $\downarrow$ & mDINO $\uparrow$ & FID $\downarrow$ & FVD $\downarrow$ & Img.Q. $\uparrow$ & CamErr $\downarrow$ & PSNR $\uparrow$ & LPIPS $\downarrow$ & DINO $\uparrow$ \\
\midrule
Yume 1.5~\cite{mao2025yume} & \benchcell{72.90}{} & \benchcell{711.41}{} & \benchcell{0.672}{} & \benchcell{0.4033}{} & \benchcell{13.02}{} & \benchcell{0.6203}{} & \benchcell{0.439}{} & \benchcell{122.45}{} & \benchcell{1033.36}{} & \benchcell{0.704}{} & \benchcell{0.6215}{} & \benchcell{12.31}{} & \benchcell{0.6475}{} & \benchcell{0.426}{} \\
Aether~\cite{zhu2025aether} & \benchcell{139.72}{} & \benchcell{1145.76}{} & \benchcell{0.531}{} & \benchcell{0.1760}{} & \benchcell{12.13}{} & \benchcell{0.6137}{} & \benchcell{0.400}{} & \benchcell{161.59}{} & \benchcell{1154.21}{} & \benchcell{0.492}{} & \benchcell{0.2786}{} & \benchcell{10.99}{} & \benchcell{0.6403}{} & \benchcell{0.378}{} \\
DeepVerse~\cite{chen2025deepverse} & \benchcell{153.54}{} & \benchcell{1166.30}{} & \benchcell{0.495}{} & \benchcell{0.4077}{} & \benchcell{12.96}{} & \benchcell{0.6497}{} & \benchcell{0.356}{} & \benchcell{161.64}{} & \benchcell{937.65}{} & \benchcell{0.444}{} & \benchcell{0.3722}{} & \benchcell{12.23}{} & \benchcell{0.6659}{} & \benchcell{0.343}{} \\
Lingbot~\cite{team2026advancing} & \benchcell{65.04}{} & \benchcell{866.90}{} & \benchcell{0.675}{} & \benchcell{0.3161}{} & \benchcell{11.52}{} & \benchcell{0.6217}{} & \benchcell{0.444}{} & \benchcell{86.73}{} & \benchcell{588.54}{} & \benchcell{0.775}{} & \benchcell{0.2570}{} & \benchcell{12.18}{} & \benchcell{0.4967}{} & \benchcell{0.544}{} \\
FantasyWorld~\cite{dai2026fantasyworld} & \benchcell{82.87}{} & \benchcell{812.04}{} & \benchcell{0.557}{} & \benchcell{0.3194}{} & \benchcell{10.99}{} & \benchcell{0.6027}{} & \benchcell{0.450}{} & \benchcell{188.05}{} & \benchcell{1517.62}{} & \benchcell{0.559}{} & \benchcell{0.5406}{} & \benchcell{11.82}{} & \benchcell{0.6439}{} & \benchcell{0.366}{} \\
\midrule
Lyra 2.0~\cite{shen2026lyra} & \benchcell{\underline{34.66}}{} & \benchcell{482.67}{} & \benchcell{0.697}{} & \benchcell{0.1397}{} & \benchcell{13.55}{} & \benchcell{0.5159}{} & \benchcell{0.533}{} & \benchcell{\underline{56.84}}{} & \benchcell{\underline{346.52}}{} & \benchcell{0.741}{} & \benchcell{\textbf{0.0556}}{} & \benchcell{\underline{13.75}}{} & \benchcell{\underline{0.4379}}{} & \benchcell{0.619}{} \\
SANA-WM~\cite{zhu2026sana} & \benchcell{52.56}{} & \benchcell{667.06}{} & \benchcell{\underline{0.738}}{} & \benchcell{0.1793}{} & \benchcell{12.48}{} & \benchcell{0.6362}{} & \benchcell{0.477}{} & \benchcell{112.92}{} & \benchcell{726.73}{} & \benchcell{0.712}{} & \benchcell{0.2041}{} & \benchcell{12.86}{} & \benchcell{0.6107}{} & \benchcell{0.486}{} \\
AlayaWorld~\cite{team2026alayaworld} & \benchcell{48.94}{} & \benchcell{738.38}{} & \benchcell{0.660}{} & \benchcell{0.1849}{} & \benchcell{12.22}{} & \benchcell{0.6027}{} & \benchcell{0.493}{} & \benchcell{93.67}{} & \benchcell{643.91}{} & \benchcell{0.744}{} & \benchcell{0.2172}{} & \benchcell{12.45}{} & \benchcell{0.5252}{} & \benchcell{0.535}{} \\
\midrule
SWM1 (SF)~\cite{seo2026grounding} & \benchcell{40.04}{} & \benchcell{561.45}{} & \benchcell{0.670}{} & \benchcell{0.2322}{} & \benchcell{14.04}{} & \benchcell{0.4951}{} & \benchcell{0.550}{} & \benchcell{73.24}{} & \benchcell{474.26}{} & \benchcell{0.732}{} & \benchcell{0.4166}{} & \benchcell{13.19}{} & \benchcell{0.4773}{} & \benchcell{0.553}{} \\
\rowcolor{BenchRow}
\textbf{SWM2 (SF)} & \benchcell{38.65}{\benchbetter{}} & \benchcell{\underline{422.70}}{\benchbetter{}} & \benchcell{\textbf{0.748}}{\benchbetter{}} & \benchcell{0.1286}{\benchbetter{}} & \benchcell{14.53}{\benchbetter{}} & \benchcell{0.5084}{\benchworse{}} & \benchcell{0.585}{\benchbetter{}} & \benchcell{69.85}{\benchbetter{}} & \benchcell{370.09}{\benchbetter{}} & \benchcell{\textbf{0.774}}{\benchbetter{}} & \benchcell{0.1165}{\benchbetter{}} & \benchcell{13.27}{\benchbetter{}} & \benchcell{0.4840}{\benchworse{}} & \benchcell{0.606}{\benchbetter{}} \\
\midrule
SWM1 (TF)~\cite{seo2026grounding} & \benchcell{36.35}{} & \benchcell{511.80}{} & \benchcell{0.715}{} & \benchcell{\textbf{0.1091}}{} & \benchcell{\underline{14.60}}{} & \benchcell{\underline{0.4320}}{} & \benchcell{\underline{0.640}}{} & \benchcell{67.26}{} & \benchcell{373.11}{} & \benchcell{0.747}{} & \benchcell{0.2504}{} & \benchcell{\textbf{13.85}}{} & \benchcell{0.4877}{} & \benchcell{\underline{0.620}}{} \\
\rowcolor{BenchRow}
\textbf{SWM2 (TF)} & \benchcell{\textbf{34.27}}{\benchbetter{}} & \benchcell{\textbf{372.15}}{\benchbetter{}} & \benchcell{0.722}{\benchbetter{}} & \benchcell{\underline{0.1113}}{\benchworse{}} & \benchcell{\textbf{14.84}}{\benchbetter{}} & \benchcell{\textbf{0.4260}}{\benchbetter{}} & \benchcell{\textbf{0.660}}{\benchbetter{}} & \benchcell{\textbf{54.13}}{\benchbetter{}} & \benchcell{\textbf{275.01}}{\benchbetter{}} & \benchcell{\underline{0.771}}{\benchbetter{}} & \benchcell{\underline{0.0853}}{\benchbetter{}} & \benchcell{13.62}{\benchworse{}} & \benchcell{\textbf{0.4370}}{\benchbetter{}} & \benchcell{\textbf{0.674}}{\benchbetter{}} \\
\bottomrule
\end{tabular}}
\vspace{-0.3cm}
\endgroup
\end{table*}

\section{Experiments}
\label{sec:exp}

\subsection{Experimental setup}
\label{sec:exp_setup}
\paragraph{Models.}
We fine-tune Cosmos3-Nano 16B~\cite{agarwal2026cosmos3} with AdamW~\cite{loshchilov2017decoupled} on 24 H100 GPUs at a base learning rate of $4.3\times10^{-5}$.
Training progresses from 480p street generation to a 720p multi-domain model with 77-frame chunks, using the data described in \cref{sec:a_data}, with the frozen reasoning tower.
We distill a 4-step SF model from the full TF model as in \cref{sec:distill}. 
The SWM2 agent is LLM-agnostic; we test it with Claude Opus 5.5 \cite{anthropic2026opus55}, Gemma 4 \cite{team2026gemma}, and the Cosmos~3 reasoner \cite{agarwal2026cosmos3}.
Detailed setup is in \cref{sec:suppl_agent,sec:suppl_train}.

\paragraph{Benchmarks.}
For street generation, we use Busan-City-Bench and Ann-Arbor-City-Bench from SWM1 \cite{seo2026grounding}.
We construct a new aerial benchmark with 20 trajectories spanning different altitudes and camera motions, retrieving reference images mainly from panoramas unseen during training.
The simulation benchmark contains 66 scenarios, including progressive events such as collapses, landslides, explosions, alongside environmental changes (\cref{sec:suppl_bench}).

\paragraph{Metrics.}
Generation quality is evaluated with FID~\cite{heusel2017gans}, FVD~\cite{unterthiner2018towards}, and VBench image quality~\cite{huang2024vbench}, alongside camera error and scene fidelity.
Street mPSNR, mLPIPS, and static-region DINO similarity exclude transient objects following SWM1; aerial PSNR, LPIPS, and DINO compare generated frames with held-out real keyframes.
Simulation evaluation covers simulation success, scene preservation, visual quality, and motion following~\cite{lee2026moviedit}, using foundation-model critics, \eg, Gemma~4~\cite{team2026gemma}, DINOv2~\cite{oquab2023dinov2}, CoTracker3~\cite{karaev2025cotracker3}.
Metric details are in \cref{sec:suppl_bench}.

\paragraph{Baselines.}
We compare SWM2 with SWM1 under TF and SF settings alongside the world models in \cref{tab:multidomain}.
For Lyra~2.0 \cite{shen2026lyra} and AlayaWorld \cite{team2026alayaworld}, we replace their memory with our retrieved references, which significantly improves their grounding (\cref{sec:suppl_bench}). On the simulation benchmark, open-source world and video-editing models in \cref{fig:simul_bench}a follow their original implementations and editing settings. We further evaluate proprietary baselines with reference conditioning: Gemini Omni~1.2 Flash~\cite{google2026geminiomni}, Luma Ray3.2~\cite{luma2026ray}, and HappyHorse~1.1 R2V~\cite{alibaba2026happyhorse}. To compare them at full capability, they additionally receive our agent-constructed drafts and detailed captions (setup in \cref{sec:external_app}).

\subsection{Multi-domain video generation}
\label{sec:exp_multidomain}
We test whether one model can preserve real city geometry while following camera trajectories across street and aerial views. SWM2 improves most metrics over SWM1 in both training settings.
Street FVD decreases by 27.3\% under TF and 24.7\% under SF, while aerial camera error decreases by 65.9\% and 72.0\%, respectively.
The TF model also achieves the best LPIPS and DINO in both domains. 
\Cref{fig:main_qual} illustrates the distinction: competing models often deviate from the aerial route or disregard references, whereas SWM2 more faithfully retains the city geometry.

\subsection{Simulation control and scene preservation}
\label{sec:exp_sim}
\begin{figure*}[t]
    \centering
    \includegraphics[width=\textwidth]{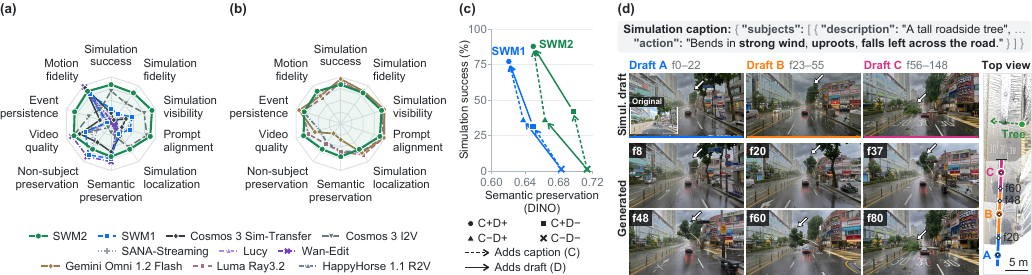}
    \vspace{-0.7cm}
    \caption{\textbf{Simulation benchmark and ablation.} Comparisons with (\textbf{a}) open-source and (\textbf{b}) proprietary baselines on simulation criteria. Higher normalized scores are better, with axis ranges in \cref{sec:suppl_bench}. (\textbf{c}) Simulation success against DINO similarity with/without the simulation caption (C) and draft (D). (\textbf{d}) Qualitative example from the simulation benchmark: a typhoon uproots a roadside tree. Drafts provide the event's spatial realization, while the video world model generates its temporal evolution (\eg, a tree falling) guided by the caption.}
    \vspace{-0.2cm}
    \label{fig:simul_bench}
\end{figure*}

We evaluate whether the requested event can be realized while retaining the surrounding city and its camera motion. SWM2 balances event realization with scene and motion preservation. Simulation success rises from 31.8\% (SWM1) to 83.3\% (SWM2 with both the caption and draft).
Wan-Edit better preserves the scene but rarely realizes events, showing why preservation alone cannot measure simulation quality.
All proprietary baselines largely follow the described event but show weaker motion continuity and viewpoint drift.
We attribute this partly to the conditioning mismatch: map references span different capture times, whereas these models may expect temporally coherent inputs. SWM2 is robust to cross-temporal reference variation.

\subsection{Ablation study and analysis}
\label{sec:exp_ablation}
\begin{table}[t]
\centering
\begingroup
\small
\definecolor{AblationFull}{RGB}{235,247,239}
\setlength{\tabcolsep}{4pt}
\renewcommand{\arraystretch}{1.12}
\vspace{-0.2cm}
\caption{\textbf{World model ablations on the aerial benchmark.} Each row changes one component (Comp.) of the full model. \textit{Canonical coord.} replaces joint geometry warping (\cref{sec:a_model}) with the canonical-coordinate warping of Lyra~2.0~\cite{shen2026lyra}, \textit{joint camera norm.} is the shared street and aerial camera normalization (\cref{eq:camera_translation}), and \textit{motion-view decouple.} samples camera paths and viewing directions independently in the training data (\cref{fig:dataset_overview}c).}
\label{tab:ablation_main}
\vspace{-0.1cm}
\resizebox{\linewidth}{!}{%
\begin{tabular}{llccccccc}
\toprule
Comp. & Variant & FID $\downarrow$ & FVD $\downarrow$ & Img.Q. $\uparrow$ & CamErr $\downarrow$ & PSNR $\uparrow$ & LPIPS $\downarrow$ & DINO $\uparrow$ \\
\midrule
\rowcolor{AblationFull}
  & \textbf{Full} & \textbf{64.30} & \textbf{312.0} & \underline{0.749} & 0.1576 & 13.27 & \textbf{0.456} & \textbf{0.606} \\
\midrule
RoPE & w/o GPS-band RoPE & 72.90 & \underline{340.0} & 0.731 & \textbf{0.1393} & 13.39 & 0.469 & 0.596 \\
\multirow{2}{*}{Warping} & w/ canonical coord. \cite{shen2026lyra} & 95.26 & 537.9 & 0.691 & \underline{0.1537} & 12.44 & 0.507 & 0.565 \\
 & w/o joint geometry & 68.55 & 349.2 & \textbf{0.750} & 0.1740 & \underline{13.45} & 0.463 & 0.601 \\
Camera & w/o joint camera norm. & 103.44 & 632.2 & 0.736 & 0.2416 & 12.26 & 0.525 & 0.545 \\
Data & w/o motion-view decouple. & \underline{69.22} & 418.8 & 0.744 & 0.1890 & \textbf{13.48} & \underline{0.458} & \underline{0.601} \\
\bottomrule
\end{tabular}
}
\vspace{-0.6cm}
\endgroup
\end{table}

\paragraph{Draft and caption ablation.}
\Cref{fig:simul_bench}c separates the two conditions constructed by the agent.
For both SWM1 and SWM2, either input raises success from near zero, and their combination achieves the highest success.
Without either, the model best preserves the original scene but does not simulate the requested change.
Adding the draft or caption therefore trades some semantic preservation for event realization; SWM2 achieves higher success or preservation than SWM1 in each matched condition.

\paragraph{World model.}
We isolate the conditioning and data choices on the aerial benchmark, training each variant for 2K iterations under matched settings.
In \cref{tab:ablation_main}, joint camera normalization improves both FVD and camera error, which increase from 312.0 to 632.2 and from 0.1576 to 0.2416 when it is removed.
Removing joint geometry warping or motion-view decoupling also worsens FVD and camera error, while GPS-band RoPE improves FVD and perceptual fidelity.

\begin{figure}[t]
    \centering
    \includegraphics[width=0.95\linewidth]{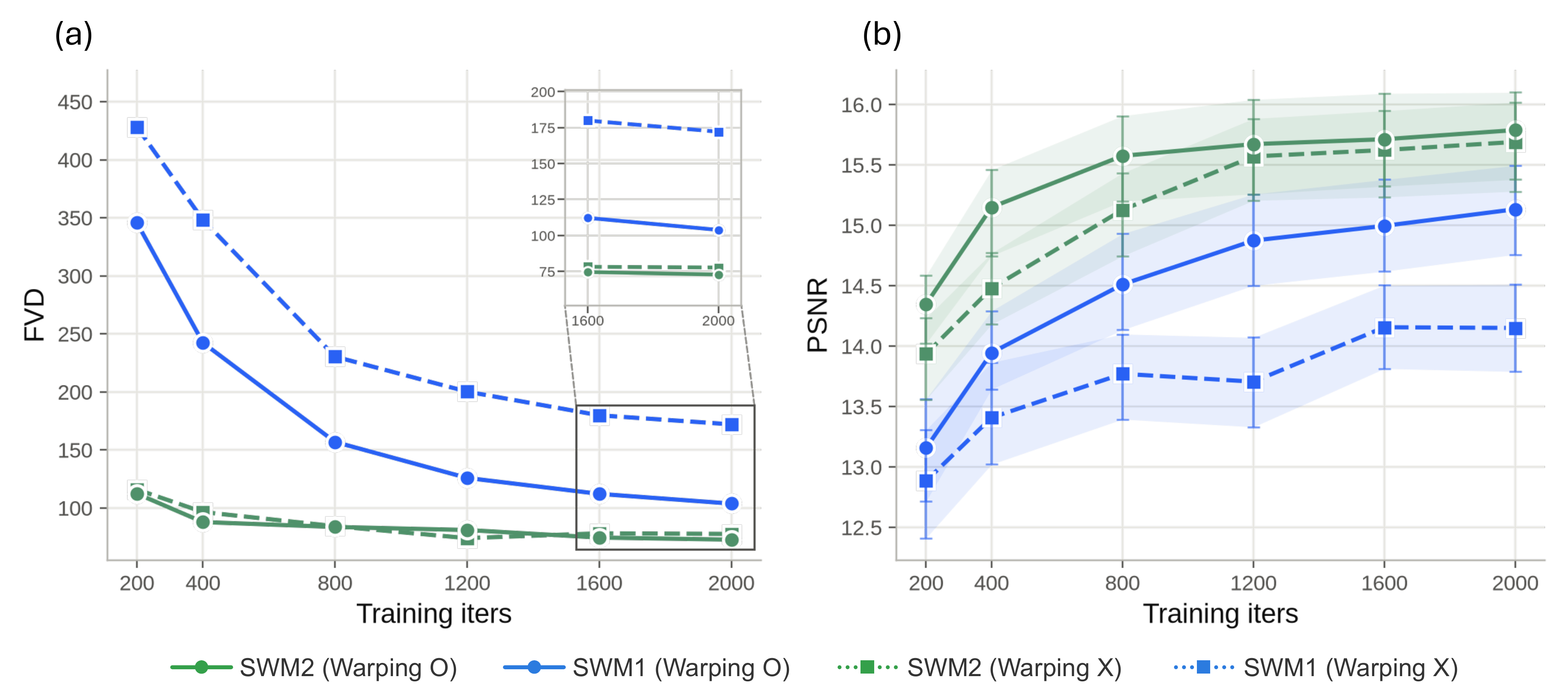}
    \vspace{-0.25cm}
    \caption{\textbf{Early convergence.} (a) FVD and (b) PSNR on interpolated aerial training clips, with and without warping. Error bars in (b): 95\% confidence intervals over 256 evaluation clips.}
    \label{fig:fvd}
    \vspace{-0.3cm}
\end{figure}

\paragraph{Early convergence.}
We compare early convergence on shared map aerial data, measuring FVD and PSNR against interpolated training clips (\cref{fig:fvd}).
SWM2 converges faster and is less sensitive to removing warping.
Without warping, SWM1 exhibits poor camera adherence, whereas SWM2 faithfully follows aerial turns (qualitative comparisons in \cref{sec:suppl_more}).
Warping appears to offer limited gains for SWM2 in this small-data, short-chunk setting, but remains critical on held-out long trajectories (\cref{tab:ablation_main,sec:suppl_more}).

\paragraph{Geometry-conditioned interpolation.}
\label{sec:exp_data}
\begin{table}[t]
\centering
\begingroup
\small
\definecolor{AblationFull}{RGB}{235,247,239}
\setlength{\tabcolsep}{4pt}
\renewcommand{\arraystretch}{1.12}
\caption{\textbf{Geometry-conditioned interpolator ablations.} Warp.\ and Cam.\ condition on depth-warped keyframes and camera poses, and GPS spaces keyframes by GPS distance instead of uniformly in time, tested only on aerial data (--).}
\vspace{-0.3cm}
\label{tab:ablation_interpolator}
\newcommand{\ablationon}{\textcolor{green!45!black}{\ensuremath{\checkmark}}}
\newcommand{\ablationoff}{\textcolor{black!40}{\ensuremath{\times}}}
\resizebox{\linewidth}{!}{%
\begin{tabular}{cccccccccccc}
\toprule
\multicolumn{3}{c}{Conditioning} & \multicolumn{3}{c}{Waymo} & \multicolumn{3}{c}{Map Street} & \multicolumn{3}{c}{Map Aerial} \\
\cmidrule(lr){1-3}\cmidrule(lr){4-6}\cmidrule(lr){7-9}\cmidrule(l){10-12}
Warp. & Cam. & \shortstack{GPS} & PSNR $\uparrow$ & SSIM $\uparrow$ & LPIPS $\downarrow$ & PSNR $\uparrow$ & SSIM $\uparrow$ & LPIPS $\downarrow$ & PSNR $\uparrow$ & SSIM $\uparrow$ & LPIPS $\downarrow$ \\
\midrule
\rowcolor{AblationFull}
\ablationon & \ablationon & \ablationon & \textbf{25.45} & \textbf{0.770} & \textbf{0.142} & \textbf{21.88} & \textbf{0.647} & \textbf{0.109} & \textbf{17.81} & \textbf{0.491} & \textbf{0.287} \\
\midrule
\ablationoff & \ablationon & \ablationon & \underline{24.34} & \underline{0.727} & \underline{0.161} & \underline{20.57} & \underline{0.582} & 0.141 & 17.48 & 0.484 & 0.304 \\
\ablationoff & \ablationoff & \ablationon & 24.26 & 0.724 & 0.163 & 20.56 & 0.579 & \underline{0.139} & 16.83 & 0.477 & 0.334 \\
\ablationon & \ablationon & \ablationoff & -- & -- & -- & -- & -- & -- & \underline{17.72} & \underline{0.490} & \underline{0.296} \\
\bottomrule
\end{tabular}
}
\vspace{-0.5cm}
\endgroup
\end{table}

We ablate camera and warping conditions by initializing all interpolator variants from Cosmos3-Nano and training under matched settings. Full geometric conditioning achieves the best PSNR, SSIM, and LPIPS across Waymo, street-level, and aerial keyframe sets (\cref{tab:ablation_interpolator}). GPS-based keyframe placement further improves aerial fidelity over uniform temporal spacing. This ablation is restricted to aerial data, as street-level keyframes are already nearly uniformly spaced.
\vspace{-0.1cm}
\section{Conclusion}
\label{sec:conclusion}
\vspace{-0.1cm}
SWM2 integrates an end-to-end agentic workflow, multimodal RAG, and a multi-scale video world model to simulate real cities from ground to sky. It provides a promising basis for dynamic digital twins and synthetic data generation for downstream tasks. Future work would improve scenario fidelity through RL under scarce simulation videos.

\section*{LLM Usage Statement}
We used Claude (Anthropic) through Claude Code to draft and edit text in the abstract, method, experiments, captions, and supplement, and to check \LaTeX{} formatting and notation.
We also used Codex (OpenAI) to revise the draft and edit figures.
The authors reviewed all generated text, verified all numbers and citations, and take full responsibility for the paper.
As part of the proposed method, an LLM policy plans the simulation, VLMs verify drafts and write training captions, and the simulation benchmark uses VLM-based scoring \cite{team2026gemma, lee2026moviedit} (\cref{sec:agent,sec:a_data,sec:exp_sim}).
\subsubsection*{Acknowledgments}
We would like to sincerely thank everyone at NAVER AI Lab and NAVER LABS who contributed their time, expertise, and feedback throughout this work. We are grateful to Junyoung Seo and Sangdoo Yun for early-stage discussions and to Geonmo Gu for setting up the infrastructure. We also thank Jongchae Na, Hye Kyung Byun, and ByoungSuk Ji for their guidance on the use of map data and metadata. Their support and collaboration are greatly appreciated. This work was supported by the Institute of Information \& communications Technology Planning \& Evaluation (IITP) grant funded by the Korean government(MSIT) (No. RS-2024-00457882, National AI Research Lab Project).

{
    \small
    \bibliographystyle{ieeenat_fullname}
    \bibliography{main,supplementary}
}

\clearpage
\appendix
\maketitlesupplementary
\startcontents[appendix]
\noindent\textbf{Contents}
\printcontents[appendix]{}{1}{\setcounter{tocdepth}{2}}
\vspace{1em}

\definecolor{SupGain}{RGB}{0,119,78}
\definecolor{SupLoss}{RGB}{186,45,45}
\definecolor{SupRow}{RGB}{235,247,239}
\newcommand{\supcell}[2]{\makebox[0.65em]{}#1\makebox[0.65em][r]{#2}}
\newcommand{\supbetter}{\textcolor{SupGain}{\ensuremath{\scriptscriptstyle\blacktriangle}}}
\newcommand{\supworse}{\textcolor{SupLoss}{\ensuremath{\scriptscriptstyle\blacktriangledown}}}

\section{Agentic simulation}
\label{sec:suppl_agent}

The agent turns a short request into the three conditions of the world model: a camera trajectory, a simulation draft of the references, and captions (\cref{fig:agent}).
Different models produce them, an image editing model per reference and a captioner per window, so the main difficulty is keeping them consistent with each other and with the real city.
All conditions are therefore derived from one \textit{event plan}, grounded in city records and explicit calculations, so every view and caption describes the same event at the same location and time.
We describe execution (\cref{sec:suppl_agent_execution}), grounding and camera planning (\cref{sec:suppl_agent_camera}), the event plan (\cref{sec:suppl_agent_constraints}), drafting (\cref{sec:suppl_agent_drafting}), verification and repair (\cref{sec:suppl_agent_checks}), and the resulting conditions (\cref{sec:suppl_agent_conditioning}), followed by an ablation of the feedback loop (\cref{sec:suppl_agent_ablation}).

\subsection{Execution and shared state}
\label{sec:suppl_agent_execution}

An LLM policy runs each module by writing one short Python cell per step that calls tools in a persistent kernel~\cite{cho2026spatialclaw}, and reads the printed results and images before the next step.
Tools wrap record queries, geometric measurements, physical calculations, image editing, and detection. The LLM policy decides what to measure and what to do next, while every value it uses is computed by code.
The modules share their results through \texttt{SceneState}: the task, the evidence, the route and its references, the event plan, the drafted references with their check results, and generations.

Query understanding activates only the required modules: factual queries require evidence, exploration adds camera planning, and simulation uses the full workflow (\cref{tab:activation}). Downstream modules can reject unusable results with an explicit reason, for example when no route reference shows the event site. The corresponding module then revises its output, invalidating previous dependent results.

Tool preconditions enforce dependencies and cost limits while permitting modules to be skipped, reordered, or revisited as needed. Every call and event-plan revision is logged with its inputs, outputs, and reason, so a scenario can be replayed and each decision traced to its evidence.

\begin{figure*}[t]
\centering
\includegraphics[width=\textwidth]{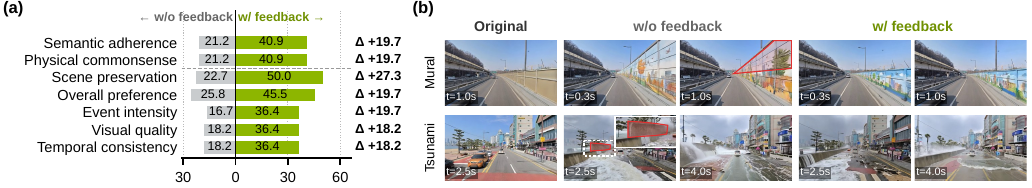}
\vspace{-0.3cm}
\caption{\textbf{Ablation of the feedback loop.} (a) Preference rates (\%) across simulation benchmark scenarios. Feedback improves all seven criteria, most notably scene preservation (+27.3 percentage points). Semantic adherence and physical commonsense follow VideoPhy-2~\cite{bansal2026videophy}. (b) Mural and tsunami examples illustrate how feedback corrects unintended geometric changes. Without feedback, the mural extends beyond the original barrier. The surge wall requested against a tsunami also shows inconsistent geometry (red insets) without feedback. Feedback repairs these artifacts while retaining the intended edits.}
\vspace{-0.4cm}
\label{fig:suppl_agent_ablation}
\end{figure*}

\subsection{Grounding and camera planning}
\label{sec:suppl_agent_camera}

Grounding identifies the site and quantities governing the scenario; camera planning selects a trajectory that makes the event observable. City records guide site and route selection, while references support scene measurements.

\paragraph{Evidence.}
The policy selects data sources and query filters on demand and determines when sufficient evidence has been collected. For example, ``a fire next to the tallest building near the river'' triggers a river lookup, a nearby building query ranked by height, and a distance check. Each result becomes an evidence item for downstream reasoning.

Database tools query place, building, terrain, and road records from the outset to support site and route selection (\cref{tab:scenario_evidence}). After route selection, perception tools such as DA3 depth estimation~\cite{lin2025depth} and SAM3 segmentation~\cite{carion2026sam} measure the retrieved views. For each scenario, the agent decides whether to retrieve evidence, compute it from explicit formulas and inputs, or record an assumption.

\begin{table}[t]
\centering
\caption{\textbf{Example geospatial database sources.} The databases queried by the search and query tools in our experiments. Place search runs over one index that merges the place sources, named buildings, panorama place labels, and peaks and river reaches extracted from the elevation model.}
\vspace{-0.4cm}
\label{tab:scenario_evidence}
\begingroup
\footnotesize
\setlength{\tabcolsep}{2.5pt}
\renewcommand{\arraystretch}{1.1}
\begin{tabular}{@{}l>{\raggedright\arraybackslash}p{.33\linewidth}lc@{}}
\toprule
Category & Source & Information & Pub. \\
\midrule
\multirow{2}{*}{Places} & VISIT SEOUL Open API~\cite{sto2025visitseoul} & Attractions, parks & \checkmark \\
 & SEMAS Commercial District Information~\cite{semas2026commercial} & Stores, facilities & \checkmark \\
\midrule
\multirow{2}{*}{Structures} & MOLIT GIS Building Integrated Information~\cite{molit2026buildings} & Height, floors, use & \checkmark \\
 & OpenStreetMap~\cite{OpenStreetMap} & Bridges, waterways & \checkmark \\
\midrule
Terrain & Copernicus DEM GLO-30~\cite{esa2024copernicus} & Elevation, slope & \checkmark \\
\midrule
Imagery & Panorama capture metadata & Locations, connectivity & -- \\
\bottomrule
\end{tabular}
\endgroup
\end{table}

\paragraph{Camera trajectory.}
The trajectory must keep the site visible and provide nearby references for every generation window. The planner validates a supplied route or searches the street-level or aerial panorama graph using Dijkstra's algorithm, penalizing sparse coverage and large spatial gaps. It then smooths and resamples the path into camera poses. Selected references and their registered depths and poses (\cref{sec:suppl_warp}) support drafting and generation. For observer reactions, such as braking before a sinkhole, the planner adjusts speed while preserving the path and event location.

\subsection{Event plan and physical constraints}
\label{sec:suppl_agent_constraints}

A shared \textit{event plan} defines all downstream conditions. It records event scope (local or scene-wide), a 3D bounding box in the real-world frame, onset time, and temporal \textit{stages}, each with a start time and simulation instruction. References are assigned stages according to their observation times. One or two \textit{anchor references}, where the event is most visible, are drafted first to establish its appearance across views. These fields also determine editing instructions, verification questions, and captions.

The policy initializes the plan by scenario type, checks it against retrieved evidence and per-reference event previews, and revises it before approval. Drafting begins only after approval, ensuring that all references follow the same reviewed plan.

Where applicable, physical models compute event timing and extent from measured inputs, such as a structure's fall time or a vehicle's stopping distance. Other quantities are explicitly recorded as assumptions. For example, for fog with visibility \(V\), the Koschmieder relation~\cite{israel1959koschmieders, horvath1969relationship} gives contrast transmission \(\exp(-3.912\,d/V)\) at metric depth \(d\) (\cref{fig:suppl_sim_condition}). These estimates constrain scenario planning rather than serve as criteria for evaluating generated videos.

\subsection{Simulation drafting}
\label{sec:suppl_agent_drafting}

We use Gemini 3 Pro~\cite{deepmind2025gemini3image} and Qwen-Image-2.1~\cite{qwen2026image} as image editing models, with the following controls for consistency and preservation.

\paragraph{Geometric consistency.}
The agent projects the 3D site into each reference using its depth and pose to define an occlusion-aware outline and allowed editing region. Spatially extended changes, such as flood boundaries or visibility limits, use depth bands; changes to existing objects use segmentation masks. Anchor references are drafted first. For local events, depth-based reprojection transfers the anchor edit to other views as a placement guide. For planar targets, including roofs, facades, and signs, feature-matched homographies~\cite{lowe2004distinctive} verify consistent surface placement.

\paragraph{Scale consistency.}
An image model tends to draw a small, distant target too large and too close. The agent therefore edits small targets within enlarged crops around their projections, then composites the results into the original views with feathered boundaries.

\paragraph{Appearance consistency.}
Scene-wide edits are generated independently, without other drafted views as inputs, and color-matched to the anchor. Atmospheric edits separate sky and ground: generated sky pixels replace the original sky, while the ground receives only a color transform derived from the edit, preserving street objects.

\paragraph{Temporal consistency and preservation.}
References depict stages assigned by observation time, maintaining chronological progression along the trajectory. After each edit, we correct minor viewpoint shifts, restore source pixels outside the allowed region with feathered boundaries, and remove outlines or masks in the simulation guides.

\paragraph{Simulation caption.}
Drafts depict discrete event states, and captions specify the intervening dynamics. For each generation window, a vision-language model describes the scene from its references, while the event plan supplies the timeline of stages within that window. These descriptions follow the structured Cosmos~3 prompt format~\cite{agarwal2026cosmos3}. Sharing the plan keeps captions aligned with drafts: events are mentioned only in windows whose references depict them, and events visible in the first frame are described as ongoing.

\subsection{Verification and repair}
\label{sec:suppl_agent_checks}
Every draft undergoes geometric, consistency, and content checks before acceptance. Detectors evaluate viewpoint drift, edit extent and scale, unintended copying of conditioning images, and deviations from anchor placement or tone. Gemma~4-31B~\cite{team2026gemma} checks stage-specific content through yes/no questions. Any failed check flags the draft. The policy further reviews the check results and visually inspects every anchor and flagged draft before acceptance.

The agent repairs failed drafts by adjusting editing inputs and regenerating the image (\cref{fig:suppl_agent_ablation}b). Depending on the failure type, it clarifies the viewpoint, narrows the editing region, strengthens instructions, uses an enlarged crop, or changes the guide style or conditioning image. If the problem originates upstream, such as a site absent from all references, the agent revises the event plan or camera plan. Repairs are bounded by per-reference and per-scenario budgets of editor calls.

\subsection{Conditions for the world model}
\label{sec:suppl_agent_conditioning}

\begin{figure}[t]
\centering
\includegraphics[width=\linewidth]{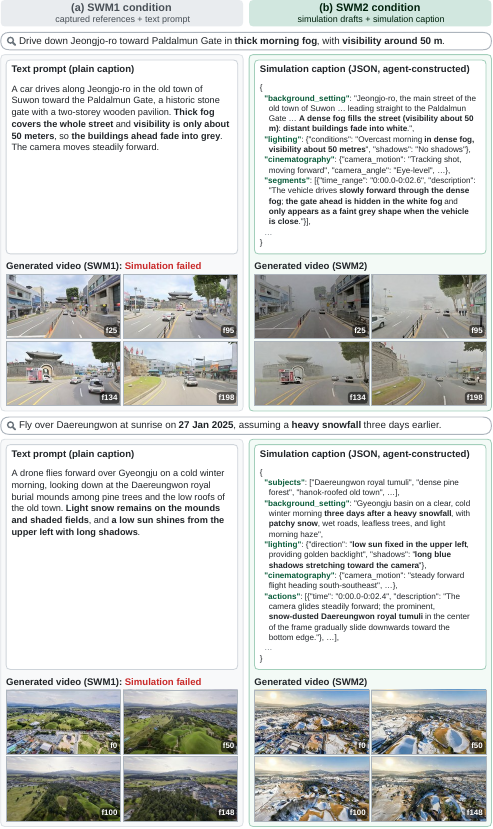}
\vspace{-0.4cm}
\caption{\textbf{Simulation conditions of SWM1 and SWM2.} Along the same camera trajectory, (a) SWM1 receives the captured references and a text prompt, and (b) SWM2 receives simulation drafts and a structured caption written by the agent. Captions of the first window are shown with key conditions in bold. For fog with visibility $V{=}50$\,m, each reference keeps the fraction $\exp(-3.912\,d/V)$ of its contrast at metric depth $d$ (\cref{sec:suppl_agent_constraints}), so the gate stays hidden until the vehicle is close. Assuming a heavy snowfall on 24 Jan 2025, the agent computes the solar exposure of the tumulus slopes over the following three days; north-facing slopes receive about 0.2 times that of flat ground, guiding the residual-snow placement. The agent also chooses the morning hour at which the low sun falls inside the view.}
\vspace{-0.4cm}
\label{fig:suppl_sim_condition}
\end{figure}

For each generation window, we assemble the confirmed simulation drafts, caption (\cref{sec:suppl_agent_drafting}), and camera parameters. Generated videos are evaluated separately. \Cref{fig:suppl_sim_condition} contrasts these conditions with those of SWM1, which receives the unedited references and a plain text prompt.

\subsection{Ablation of the feedback loop}
\label{sec:suppl_agent_ablation}

We compare the full workflow with a single-pass variant that edits each reference once across simulation benchmark scenarios, while keeping the image editor, captioning rules, video generator, and seed fixed. Gemini 4 Argon~\cite{deepmind2026gemini4argon} evaluates each video pair in both orders. Semantic adherence and physical commonsense follow VideoPhy-2~\cite{bansal2026videophy} to test whether feedback makes the simulated event more faithful and physically plausible, while other criteria test whether it also preserves the surrounding scene, reaches the requested event intensity, and improves visual quality, temporal consistency, and overall preference. The full workflow is preferred on every criterion (\cref{fig:suppl_agent_ablation}a), with the largest margin in scene preservation, as the verification stage catches distorted structures before video generation (\cref{fig:suppl_agent_ablation}b).

\begin{figure}[t]
\centering
\includegraphics[width=\linewidth]{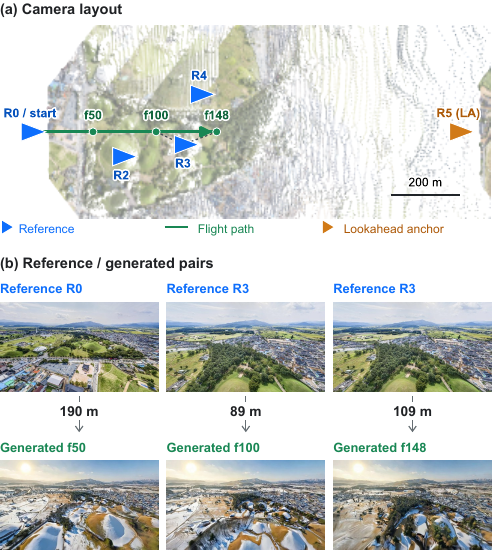}
\caption{\textbf{Aerial reference geometry.} (a) Retrieved image references and the requested flight path; R5 is the virtual lookahead anchor. (b) Generated frames and their nearest image references in the corresponding generation window. Distances indicate horizontal camera separation.}
\label{fig:suppl_reference_geometry}
\end{figure}

\section{Datasets}
\label{sec:suppl_data}

\begin{figure*}[t]
    \centering
    \includegraphics[width=\textwidth]{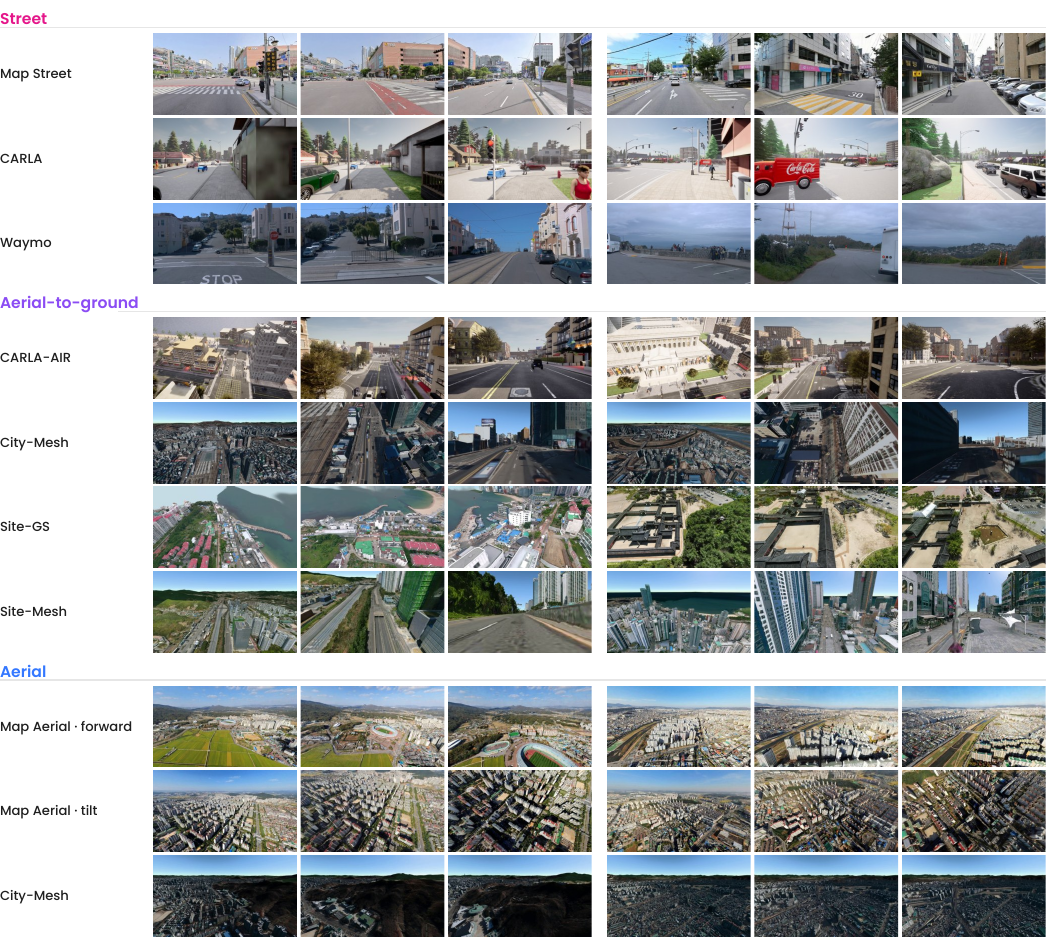}
    \caption{\textbf{Dataset examples.} Three frames from each of two clips per source, grouped by domain: street (Map Street, CARLA, Waymo), aerial-to-ground (CARLA-AIR, City-Mesh, Site-GS, Site-Mesh), and aerial (Map Aerial with forward and tilting views, City-Mesh).}
    \label{fig:supp_dataset_samples}
\end{figure*}

\Cref{fig:supp_dataset_samples} shows examples of the street, aerial, and aerial-to-ground training data.
Retrieved aerial references can lie away from the generated views, requiring novel-view synthesis along the camera trajectory (\cref{fig:suppl_reference_geometry}).

\subsection{Synthetic aerial and aerial-to-ground data}
\label{sec:suppl_synthetic_alike}

To supplement sparse aerial photographs with a wider range of motion and altitude, we combine simulator renderings with reconstructions of real urban environments (\cref{fig:dataset_overview}).
The city-scale meshes are based on public 3D data from the Seoul Metropolitan Government~\cite{molit2026vworld}, provided by a local map service provider with permission for research purposes.\footnote{\url{https://www.naverlabs.com/en/blogDetail?seq=33824}}
Site-scale meshes and Gaussian-splatting reconstructions provide additional local coverage; the latter are built from dedicated image captures.\footnote{\url{https://www.naverlabs.com/en/blogDetail?seq=34089}}
We describe aerial and aerial-to-ground trajectory construction below, identifying the rendering sources by the names in \cref{fig:dataset_overview}.

\subsubsection{Aerial trajectories}
\label{sec:suppl_aerial_trajectories}
\label{sec:suppl_city_mesh}
\paragraph{City-Mesh.}
We render city-scale meshes with CesiumJS~\cite{cesium2026cesiumjs} to generate aerial flights and aerial-to-ground descents.
To match the real aerial training data, trajectories fly at 300\,m, the altitude of the real high-resolution captures over Seoul, with a horizontal FOV of $110^\circ$ and a base pitch of $-22^\circ$; each clip has 85 frames at 16\,fps and $1024\times576$.
The per-frame pitch varies within $[-45^\circ,-5^\circ]$, and the viewing direction is controlled independently of the direction of travel.

\paragraph{Flight motion.}
To cover the varied motion users request in simulation, trajectories go beyond the straight, constant-speed flights of real surveys.
Each composes primitives along four independent axes: path shape (straight, S-curve, lane change, U-turn, spiral), speed (constant, brake, stop-and-go, accelerate, decelerate), gaze (aligned, yaw offset, yaw sweep, yaw wobble, pitch nod, gaze lock), and altitude (hold, climb, descend, bob).
Of the 5,000 clips, about 2,000 vary a single axis and 3,000 combine two or three.

\paragraph{City-Mesh references.}
To keep the retrieval setting of SWM1, reference positions are taken from real aerial captures within 1.2\,km of the trajectory, and the reference images are rendered from the mesh at those positions so that they match the synthetic target frames (real clips use the real photographs).
As in SWM1, the four references surround the trajectory: \emph{backward} (the first frame), \emph{ahead} along the direction of travel, and one on each side.

\paragraph{Site-GS aerial flights.}
Site-GS also provides low-altitude flights with straight paths and single turns (\cref{tab:suppl_sources}).
Its reconstruction and reference-bank construction are described below together with its altitude-transition clips.

\subsubsection{Aerial-to-ground trajectories}
\label{sec:suppl_a2g_trajectories}
\paragraph{City-Mesh and Site-Mesh.}
From City-Mesh, we render 5{,}000 aerial-to-ground clips over Seoul with 4{,}624 distinct landing sites.
Each path descends from 300\,m above ground (or the lower local capture altitude) to the 2.5\,m street-view camera height and lands at a real street-view panorama position.
To avoid buildings, the camera flies freely only above 120\,m and follows road centerlines below.
The horizontal distance $d$ between start and landing sets the descent, from a shallow glide (${\sim}31^\circ$) at $d=500$\,m to a steep dive (${\sim}80^\circ$) at $d=50$\,m; we sample $d$ from 50 to 500\,m in steps of 50\,m, with 500 clips per value.

Site-Mesh supplements city-scale coverage with higher-quality street-level meshes of five urban areas.
We render 415 aerial-to-ground clips from these meshes with the same descent, height-dependent camera settings, and references.

\paragraph{Bridging the two domains.}
Street-level footage has a horizontal FOV of $82.1^\circ$ and moves 0.3\,m per frame, whereas aerial footage has $110^\circ$ and 7.06\,m, a roughly 23-fold difference in camera speed.
We therefore set the camera speed, the intrinsics $\mathbf K$, and the base pitch ($-22^\circ\!\to\!0^\circ$) as deterministic functions of the height above ground, ensuring smooth aerial-to-ground transitions and shared intrinsics and base pitch at equal heights.

\paragraph{City-Mesh gaze.}
Each clip starts at a standard aerial view and ends at a street-level view along the road.
In between, the pitch moves smoothly to a target $\phi$, holds it until 40\,m above ground, and returns to $0^\circ$ at landing; for 70\% of the 2{,}000 base clips $\phi\in[-65^\circ,-40^\circ]$, and otherwise $\phi\in[-40^\circ,-22^\circ]$.
The other 3{,}000 clips (60\%) add look-around motion, namely yaw sweeps of $15$--$40^\circ$, pitch sweeps of $10$--$25^\circ$, downward glances to $[-78^\circ,-55^\circ]$, or their combinations, faded out at both endpoints; trajectories rotating more than $8^\circ$ per frame are rejected.

\paragraph{Aerial-to-ground references.}
Each clip has eight references rendered from the mesh at real capture positions: four aerial references selected as above, and four street views at the panorama positions nearest to the start, the midpoint, the landing point, and a point 50\,m beyond it along the road.
As at deployment, no references exist at intermediate altitudes, so the model must generate the transition from the aerial and street-level references alone.

\paragraph{Site-GS.}
\label{sec:suppl_site_gs}
\label{sec:suppl_carla_fv3d}
We render 3D Gaussian Splatting~\cite{kerbl20233d} reconstructions of ten urban sites in Korea, built from oblique drone images, supplemented with street-view images where available.
The clips cover a variety of camera motions, from descents and ascents to low-altitude flights and landings (\cref{tab:suppl_sources}).
Because the reconstructions are built mainly from drone views, their quality drops near the ground and in areas that the drone images cover poorly.
We check low-altitude renderings against higher-altitude views and assess ground-level renderings against nearby street-view images using LPIPS~\cite{zhang2018unreasonable}.
Landing clips use the site with street-view coverage and terminate at its capture poses.

\begin{figure*}[tb]
\centering
\includegraphics[width=\linewidth]{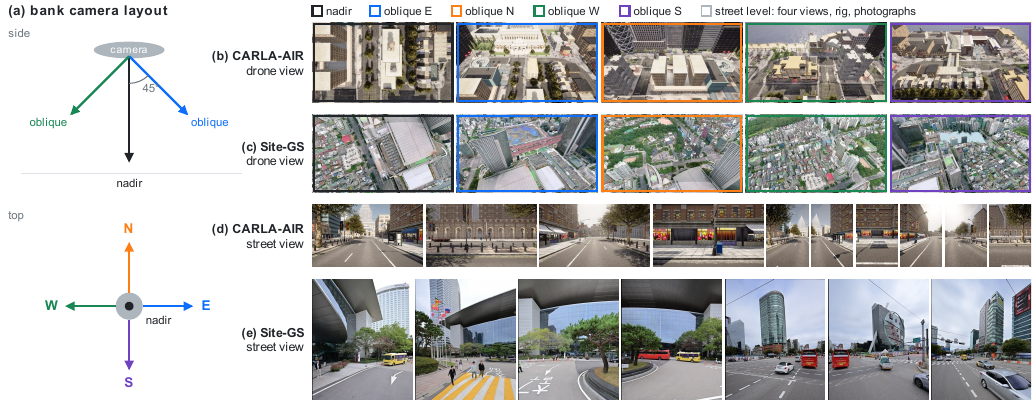} %
\caption{\textbf{Reference banks.} (a) Camera layout at each drone-view bank point, with one nadir view and four oblique views tilted by $45^\circ$ toward the cardinal directions. (b, c) The five drone views at one bank point, framed in the colors of (a). (d) CARLA-AIR street-view bank, with four views at one point and the six cameras of the rig. (e) Site-GS street-view bank, which consists of street-view images near the landing points.}
\label{fig:suppl_banks}
\end{figure*}

\paragraph{Site-GS reference banks.}
The banks are rendered once per site, independently of any trajectory.
Each point of a drone-view bank holds one nadir view and four oblique views tilted by $45^\circ$ toward the cardinal directions (\cref{fig:suppl_banks}a).
Site-GS places them on a 50\,m grid, 50\,m below the local altitude of the drone images (136 to 264\,m above ground).
For the street-view bank, Site-GS uses the street-view images near its landing points.

\paragraph{Site-GS reference selection.}
For each target frame, we keep the five drone views with the highest score $\mathrm{IoU}/(1+d/\sigma)$.
IoU is computed between the ground cells visible in the frame and in the view, with 4\,m cells; $d$ is the distance between the two cameras, and $\sigma=100$\,m.
The street-view images are not scored.
Each landing clip receives nearby street-view images and ends at a reference pose.

\begin{figure*}[t]
\centering
\includegraphics[width=\linewidth]{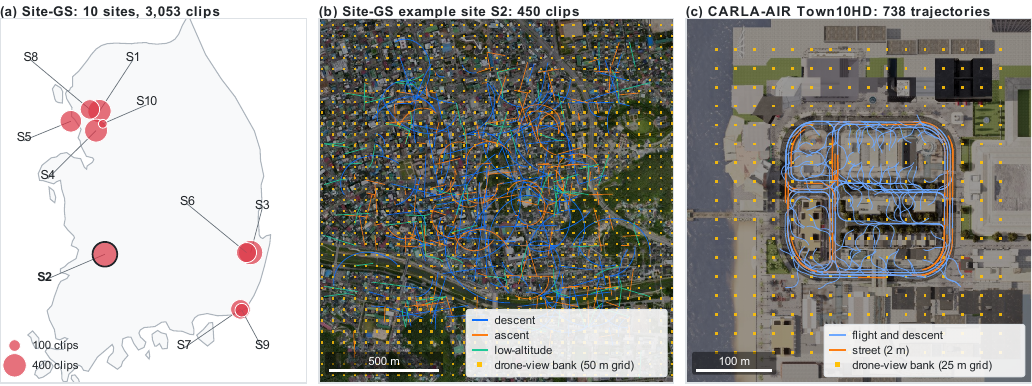} %
\caption{\textbf{Where CARLA-AIR and Site-GS were rendered.} (a) The ten Site-GS sites, with marker area proportional to the number of clips. (b) Trajectories and the drone-view bank grid at one site (S2). (c) CARLA-AIR trajectory on Town10HD, with the drone-view bank.}
\label{fig:suppl_scale}
\end{figure*}

\paragraph{CARLA-AIR~\cite{zeng2026carla}.}
\label{sec:suppl_carla_air}
We fly a free camera through the Town10HD map of the CARLA simulator~\cite{dosovitskiy2017carla}.
We select 100 ground routes from lane waypoints, approach headings, and branch choices, keeping routes that do not collide with buildings and overlap little with each other.
Along each route, the camera flies over the town, descends to the road, and then follows a vehicle route along the driving lanes of the map.
Each route is rendered with the camera pitches and yaw offsets in \cref{tab:suppl_sources}, and 23 of the routes are rendered a second time with different traffic.
Camera poses come directly from the simulator.

\begin{figure*}[tbp]
\centering
\includegraphics[width=\linewidth]{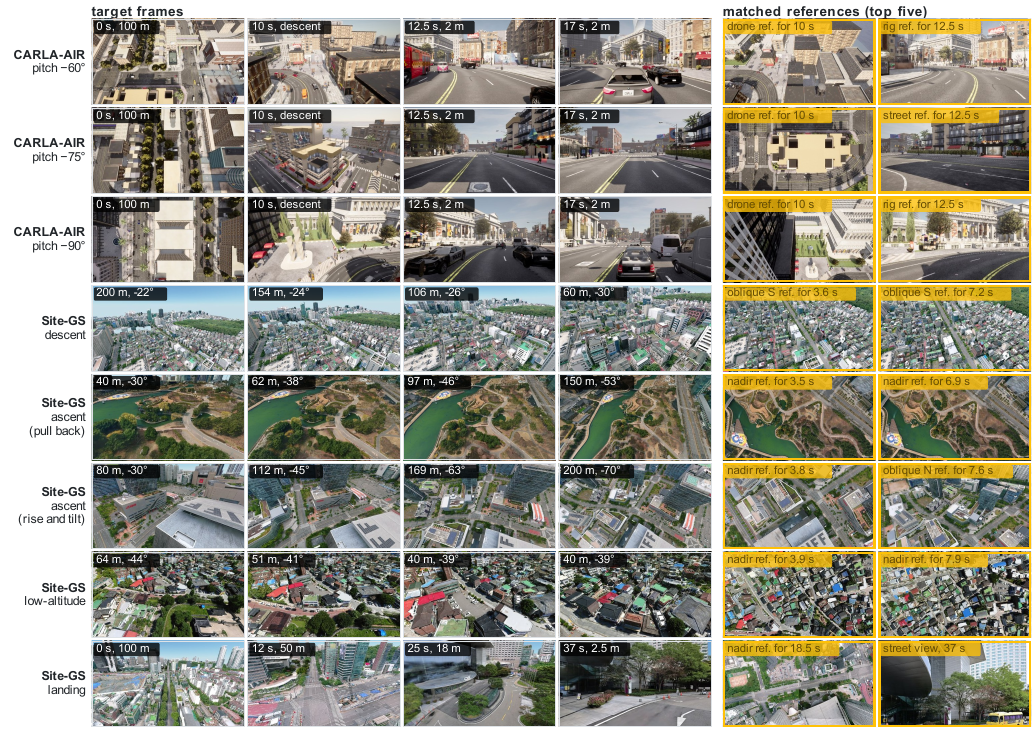} %
\caption{\textbf{Samples of CARLA-AIR and Site-GS.} Each row shows four frames of one clip, labeled with time, height, or pitch, and two references with gold borders. Each reference is matched to a later frame and is, among the top five views of that frame, the one whose viewing direction differs most from the frame. CARLA-AIR rows differ in camera pitch. Site-GS rows cover the four families, and the landing clip ends at the pose of the street-view image shown on the right.}
\label{fig:suppl_samples}
\end{figure*}

\paragraph{CARLA-AIR reference banks and selection.}
CARLA-AIR~\cite{zeng2026carla} provides drone-view and street-view banks rendered independently of the target trajectory (\cref{fig:suppl_banks}).
The drone-view bank uses the same nadir-and-four-oblique layout as Site-GS, on a 25\,m grid at heights of 80, 100, and 120\,m.
For the street-view bank, CARLA-AIR renders four views at a height of 2\,m every 15\,m along the lanes and a six-camera rig every 5\,m.
For each target frame, we keep from each bank the five views with the highest score $\mathrm{IoU}/(1+d/\sigma)$, using 2\,m ground cells and $\sigma=50$\,m.
\Cref{fig:suppl_scale,tab:suppl_sources,fig:suppl_samples} summarize Site-GS and CARLA-AIR; counts precede training-sample construction.

\begin{table*}[t]
\centering
\small
\caption{\textbf{Simulator and Gaussian-splatting sources.} AGL is the camera height above ground. CARLA-AIR has 267{,}894 frames at $1280\times720$, and Site-GS has 378{,}160 frames at $1280\times704$. In Site-GS, the horizontal FOV widens with AGL from $82.1^\circ$ at 2.5\,m to $110^\circ$ at 300\,m.}
\label{tab:suppl_sources}
\setlength{\tabcolsep}{4.5pt}
\begin{tabular}{@{}clrlll@{}}
\toprule
Source & Trajectories and motions & Clips & Frames per clip & AGL (m) & References \\
\midrule
CARLA-AIR & flight, descent, and street driving & 738 & 363 at 20\,fps & $100\to2$ & drone, street, rig \\
\quad Town10HD & \quad 3 camera pitches $\times$ 2 yaw offsets & & & & \\
\midrule
\multirow{4}{*}{\shortstack[c]{Site-GS\\10 sites}} & descent: straight, turn, orbit, cruise & 1{,}004 & 112--128 at 16\,fps & $300\to20$ & drone only \\
 & ascent: pull back, rise and tilt, rise forward, spiral & 1{,}506 & 112--128 at 16\,fps & $20\to300$ & drone only \\
 & low-altitude: straight, single turn & 502 & 112--128 at 16\,fps & $75\to30$ & drone only \\
 & landing: glide to a street-view pose & 41 & 336--612 at 16\,fps & $300\to2.5$ & drone, street \\
\bottomrule
\end{tabular}
\end{table*}

\subsection{Geometry-conditioned interpolator}
\label{sec:suppl_interp}
This section gives the training details of the interpolator in \cref{sec:multi-domain}; the conditioning and keyframe handling follow the main text, with ablations in \cref{tab:ablation_interpolator}.

\paragraph{Keyframe warping.}
For each in-between frame, we warp every keyframe into the target camera with its depth, which gives a per-pixel correspondence map with a coverage mask.
We encode the correspondences sinusoidally and add them as a bias to the queries and keys of each transformer block, weighted by the continuous projection coverage.
Each of the six keyframes in an 85-frame clip is encoded by the VAE as a single image and inserted at its temporal position in the latent sequence, where it stays clean and is excluded from the loss.

\paragraph{Training data and stages.}
We train on posed videos from Waymo, DL3DV, SEKAI, and A2D2~\cite{sun2020scalability,ling2024dl3dv,li2025sekai,geyer2020a2d2}, with depths from Depth Anything 3~\cite{lin2025depth} aligned to the metric scale of the camera poses.
We initialize the interpolator from Cosmos~3, train it at 480p, and then fine-tune it at 720p with the keyframe warping enabled (\cref{tab:suppl_interp_stages}).
During training, inner keyframes are randomly dropped or shifted in time, and the warping and camera conditions are randomly dropped so that the interpolator also works when depth is unreliable.
At inference, we generate 85 frames at $1280\times720$ and 16\,fps, placing keyframes in proportion to their GPS distance.

\begin{table}[t]
\centering
\small
\caption{\textbf{Interpolator training stages.} Both stages use AdamW ($\beta=(0.9,0.95)$) with a learning rate of $5\times10^{-5}$, 200 warm-up steps, gradient clipping at 0.1, and an EMA of the weights. Source shares are the fractions of GPUs assigned to each dataset.}
\label{tab:suppl_interp_stages}
\setlength{\tabcolsep}{3pt}
\begin{tabular}{@{}lcc@{}}
\toprule
 & Stage 1 & Stage 2 \\
\midrule
Initialization & Cosmos3-Nano~\cite{agarwal2026cosmos3} & Stage 1 \\
Resolution & 480p & 720p \\
Keyframe warping & off & on \\
Iterations & 8K & 4K \\
Token budget & 49{,}920 & 65{,}536 \\
Waymo / A2D2 & 37.5 / 33.3\% & 62.5 / 0\% \\
DL3DV / SEKAI & 20.8 / 8.3\% & 25.0 / 12.5\% \\
\bottomrule
\end{tabular}
\end{table}

\paragraph{Motion-view decoupling.}
We render each path with one of four gaze families (\cref{tab:suppl_gaze}), separating sideways viewing into pan (turn and hold) and glance (turn and return).
For turning paths, the camera passes through every keyframe pose, with positions interpolated by a cubic spline and orientations by a rotation spline~\cite{shoemake1985animating}, so the motion has no abrupt changes at keyframe indexes.
Straight paths use linear interpolation of the positions.
The orientation is built directly from the travel heading plus a yaw offset and a pitch at each frame, rather than by accumulating rotation increments, so the rendered view and the stored camera pose cannot drift apart.
The angular speed of every schedule is capped at $1^\circ$ per frame, close to the largest heading change of real turning paths ($90^\circ$ over 84 frames).
The glance family turns away and back within one clip, so its amplitude stops at $25^\circ$ under this cap.
For the pan and tilt families, the references are also rendered toward the new viewing direction, and their depths are re-estimated as in \cref{sec:suppl_warp}.

\begin{table}[t]
\centering
\small
\caption{\textbf{Gaze families for motion-view decoupling.} Yaw is relative to the travel heading and pitch starts from the base aerial pitch of $-22^\circ$. Pan and glance schedules turn either left or right. Generated clips are counted before and kept clips after filtering (\cref{sec:suppl_filter}). About 39\% of the forward, pan, and glance clips follow turning paths.}
\label{tab:suppl_gaze}
\setlength{\tabcolsep}{2.5pt}
\begin{tabular}{@{}llrr@{}}
\toprule
Family & Viewing motion & Generated & Kept \\
\midrule
Forward & along the travel heading & 9{,}702 & 9{,}089 \\
Pan & turn and hold, yaw $30,40,55^\circ$ & 4{,}851 & 4{,}219 \\
Glance & turn and return, yaw $15,20,25^\circ$ & 9{,}702 & 6{,}974 \\
Tilt & tilt down, pitch $-40^\circ$ to $-65^\circ$ & 3{,}949 & 3{,}750 \\
\midrule
Total & & 28{,}204 & 24{,}032 \\
\bottomrule
\end{tabular}
\end{table}

\begin{figure}[t]
    \centering
    \includegraphics[width=\columnwidth]{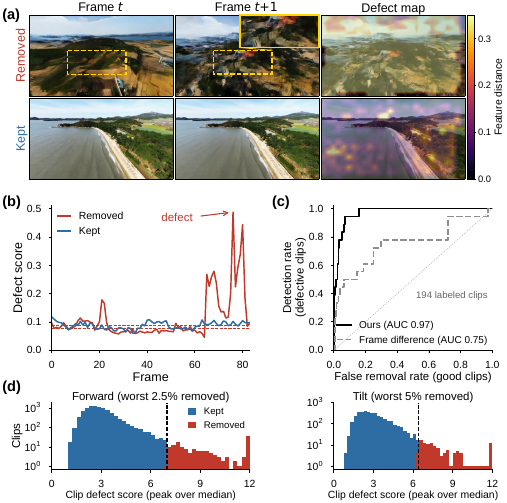}
    \caption{\textbf{Filtering interpolated aerial clips.} (a) A removed clip melts between consecutive frames (zoomed), and its defect map, the per-patch feature distance after flow alignment, is bright over the melted region, whereas a kept clip with a fast camera turn has a mostly dark map. (b) The per-frame defect score jumps at the melting frames of the removed clip and stays flat for the kept clip; dashed lines mark each clip's median. (c) On 194 hand-labeled clips (18 defective, 176 good), our filter separates defective from good clips better than the pixel difference of adjacent frames (AUC 0.97 vs.\ 0.75). (d) Clip-level defect scores, the rise of the worst frame above the clip median, for the forward and tilt families; clips right of the dashed line are removed.}
    \label{fig:suppl_filter}
\end{figure}

\subsection{Filtering and annotation}
\label{sec:suppl_filter}
We remove interpolated clips in which the content suddenly changes, such as melting textures or scene jumps (\cref{fig:suppl_filter}a).
For each pair of consecutive frames, we align the next frame to the current one with optical flow and measure the DINOv2~\cite{oquab2023dinov2} feature distance of each image patch.
Averaging this distance over the patches gives a per-frame defect score, which jumps when the content itself changes (\cref{fig:suppl_filter}b).
A clip is scored by how far its worst frame rises above its median frame.
A second score applies the same rule to the global DINOv2 feature of adjacent frames and catches whole-scene jumps for which the optical flow fails.

Within each gaze family in \cref{tab:suppl_gaze}, we remove a clip when either score is among the worst 2.5\% for forward and pan, 5\% for tilt, and 25\% for glance.
On 194 clips from an earlier interpolator, labeled by hand as defective (18) or good (176), this filter separates the two with an AUC of 0.97, compared with 0.75 for the pixel difference of adjacent frames (\cref{fig:suppl_filter}c).
We also remove forward, pan, and glance clips whose mean sky brightness varies significantly over the clip.
\Cref{tab:suppl_gaze} lists the clips retained per family. These videos receive chunk captions $\cb$ describing the scene, camera motion, and visible dynamics.
Street data keeps the cross-temporal pairing of SWM1, in which references and targets show the same place at different capture times.
Aerial data lacks comparable temporal coverage, so we augment the reference appearance photometrically while preserving scene geometry.

\section{Model architecture}
\label{sec:suppl_model}

SWM2 is fine-tuned from Cosmos3-Nano 16B~\cite{agarwal2026cosmos3}, a Mixture-of-Transformers in which a reasoning tower encodes the text and a generation tower denoises the video tokens, and the two towers share self-attention.
We keep the reasoning tower frozen and train the generation tower together with its timestep, VAE, and action projections.
All modules we add are initialized to zero, so training starts exactly from the pretrained model.
The Cosmos~3 VAE compresses videos by $16\times$ spatially and $4\times$ temporally, and with $2\times2$ patchification a 77-frame 720p clip becomes 20 latent frames of about 18.7K tokens.

\paragraph{Input sequence.}
Each sample consists of three kinds of vision inputs, the lookahead, the references, and the target, which attend to one another (\cref{fig:model}).
A sample contains up to five references, and the lookahead, like the virtual lookahead sink of SWM1, is a reference located beyond the end of the current chunk along the trajectory.
The lookahead, the references, and the first one or two history latents of the target are kept clean, while the remaining target latents are noised.
As in SWM1, temporal order is given by the temporal RoPE index rather than by the input order: the target latents take indices $0$ to $19$, and the lookahead takes the indices that follow.

\paragraph{GPS-band RoPE.}
GPS-band RoPE indicates where along the trajectory each reference was captured.
Each reference is associated with the target latent whose camera is closest to its own, and its temporal position is mapped into a separate reference band.
When two references are closest to the same latent, the more distant one is assigned the next closest unused latent.
The fixed offset $d$ separates references from the target and lookahead, while their placement within the band encodes position along the trajectory.
As a result, the model can relate a reference to the right part of the video even when its warp is weak or unavailable.

\paragraph{Camera conditioning.}
The normalized camera motion of each frame (\cref{sec:suppl_camera}) is fed through the pretrained action projection of Cosmos~3, using its driving domain for all data, so that a single action space covers every altitude.
SCoPE~\cite{yin2026scope} adds ray embeddings of the target and reference patches to the queries and keys of every generation layer after QK normalization and RoPE~\cite{su2024roformer}, with all poses expressed relative to the first target frame.

\paragraph{Warp conditioning.}
The warp (\cref{sec:suppl_warp}) and its coverage mask are combined with the target tokens by adding their linear patch embeddings to the target tokens, which is equivalent to channel-wise concatenation.

\subsection{Camera convention}
\label{sec:suppl_camera}

The normalized translation and height channel are defined in \cref{eq:camera_translation,eq:camera_height}, where $\delta$ is measured in meters over 0.1\,s in the previous camera frame, independently of the frame rate of the clip.
Within a single aerial-to-ground descent, the camera moves from about 0.5\,m to 10\,m per 0.1\,s, so no single linear rescaling fits both domains, and per-clip normalization would discard absolute speed.
Near zero, $\bar\delta$ has slope 1.35, matching the scale of the Cosmos~3 driving prior, so street-level steps keep their pretrained meaning.
AGL is the camera altitude minus the terrain elevation, and $\eta$ supplies this altitude because translation steps do not reveal how far the ground is.
The action of each frame concatenates $\bar\delta$, the unchanged rotation, and $\eta$, and the added height-channel input weights are initialized to zero so that training starts from the pretrained prior.

\subsection{Warping}
\label{sec:suppl_warp}

\begin{figure}[htbp]
    \centering
    \includegraphics[width=\linewidth]{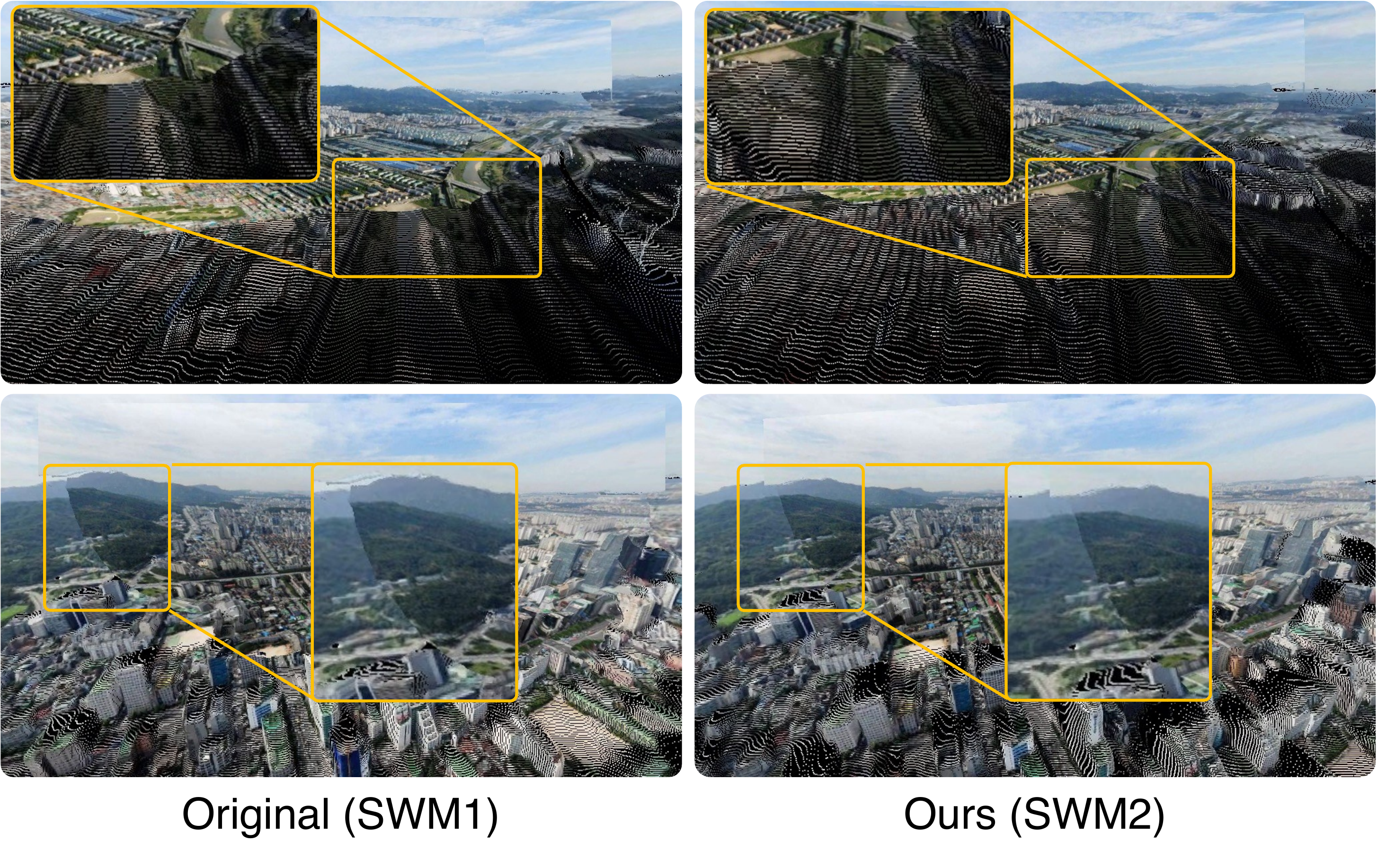}
    \caption{\textbf{Joint geometry warping.} Warped references for two aerial target views, with the SWM1 alignment (left) and our Sim(3) registration in the real-world frame (right). Insets enlarge regions where several references overlap: with SWM1, misaligned sources leave visible seams and offsets in the terrain, which our registration reduces.}
    \label{fig:warping}
\end{figure}

Warping lifts each reference pixel to 3D with its depth and intrinsics, moves it with the reference and target extrinsics, and projects it into the target view with the target intrinsics.
The reference depths and the reference and target extrinsics must therefore share one coordinate frame and scale (\cref{fig:warping}).

\paragraph{Two coordinate frames.}
DA3~\cite{lin2025depth} estimates the depths, intrinsics, and extrinsics of the images in one run jointly and places the depths and extrinsics in its own frame, with an arbitrary origin, orientation, and scale.
Images estimated in the same run therefore already share one frame and scale, whereas images from different runs do not.
The capture metadata, namely GPS position, altitude, and heading or travel direction along the trajectory, places every camera in a second frame that does not depend on the run.
We call the metric coordinate frame of this metadata, which is fixed to the city, the \textit{real-world frame}.
Every reference has both a DA3 estimate and a metadata pose in the real-world frame, and these pairs link the two frames.

\paragraph{Limitation of SWM1.}
SWM1~\cite{seo2026grounding} runs DA3 once per chunk on the targets and references together and warps in DA3's frame, which requires a target video, as in training and evaluation.
For trajectories without a target video, such as its demos, SWM1 derives the target extrinsics from the references: GPS gives the position and, through the travel direction, the heading, while pitch and roll are copied from the nearest reference; consecutive chunks, each in its own DA3 frame, are linked by matching the end cameras of each chunk to their GPS positions.
This suits street-level driving, where pitch and roll change little; we confirmed the procedure through personal communication with the SWM1 authors.
We derive trajectories in the same way to augment the aerial training data, but over aerial views and uneven terrain the copied pitch and roll shift where the reference pixels land in the target view.

\paragraph{Sim(3) registration.}
We instead run DA3 on all available images jointly and map its estimates into the real-world frame.
DA3 estimates the depths, intrinsics, and extrinsics of all references jointly, so they are consistent with one another and differ from the real-world frame by a single similarity transformation.
We estimate this Sim(3) transformation~\cite{umeyama1991least} by aligning the center $\mathbf{o}_j$ and the orientation (rotation matrix) $\mathbf{Q}_j$ of each reference camera $j$ with their metadata counterparts $\mathbf{o}_j^{*}$ and $\mathbf{Q}_j^{*}$:
\begin{align}
	\min_{s,\mathbf{R},\mathbf{t}}\; & \sum_j \lVert s\mathbf{R}\mathbf{o}_j + \mathbf{t} - \mathbf{o}_j^{*} \rVert^2
	+ \lambda \sum_j \lVert \mathbf{R}\mathbf{Q}_j - \mathbf{Q}_j^{*} \rVert_F^2 ,
	\label{eq:sim3_registration}
\end{align}
where $s$, $\mathbf{R}$, and $\mathbf{t}$ are the scale, rotation, and translation of the Sim(3) transformation, and $\lambda$ is a weight that balances the orientation term against the position term.
On a nearly straight path, the camera centers lie almost on a line, so rotating the whole reconstruction about that line moves no center; the orientation term removes this ambiguity because such a rotation still changes where each camera faces.
Applying the transformation to the reference extrinsics and scaling the reference depths by $s$ moves the DA3 estimates into the real-world frame, where they share one frame and scale with the target extrinsics.

\paragraph{Outlier references.}
A reference that remains far from its metadata position after registration is likely poorly reconstructed.
We exclude any reference whose remaining position error exceeds the median error by more than three robust standard deviations, from both the registration and the warp sources, and refit the transformation.

\paragraph{Target cameras.}
The target extrinsics are taken directly from the metadata trajectory in the real-world frame, so no mapping into DA3's frame is needed.
The target intrinsics are set to the median of the remaining reference intrinsics, so that references and targets share one camera model.

\paragraph{Temporal stability.}
Registration errors that vary from frame to frame make the warped content jitter, which the world model then has to suppress.
We measure this with a motion irregularity score that we define,
\begin{equation}
	\mathrm{MI} = \frac{\operatorname{mean}_t \bigl| f_t - \tfrac{1}{2}(f_{t-1}+f_{t+1}) \bigr|}{\operatorname{mean}_t f_t},
	\label{eq:motion_irregularity}
\end{equation}
where $f_t$ is the mean magnitude of the dense Farneb\"ack optical flow~\cite{farneback2003two} from frame $t-1$ to $t$ over the valid warped pixels (all pixels for a generated video).
MI is zero for constant or uniformly changing image speed and grows with abrupt changes, so a camera that turns steadily is not penalized, and the normalization makes slow and fast trajectories comparable; it differs from the interpolation-based motion smoothness of VBench~\cite{huang2024vbench}.
On the 20 aerial benchmark trajectories, our registration lowers MI both in the warped references and in the generated videos (\cref{tab:suppl_warp_mi}).

\begin{table}[t]
\centering
\caption{\textbf{Motion irregularity (MI) on the aerial benchmark trajectories.} Warp: the warped references the model receives. Generated: videos from models trained with each warp.}
\label{tab:suppl_warp_mi}
\begingroup
\footnotesize
\setlength{\tabcolsep}{4pt}
\renewcommand{\arraystretch}{1.1}
\begin{tabular*}{\linewidth}{@{\extracolsep{\fill}}lcccc@{}}
\toprule
 & \multicolumn{2}{c}{Warp} & \multicolumn{2}{c}{Generated} \\
\cmidrule(lr){2-3}\cmidrule(l){4-5}
 & SWM1 & Ours & SWM1 & Ours \\
\midrule
MI $\downarrow$ & \supcell{0.106}{} & \supcell{\textbf{0.090}}{\supbetter{}} & \supcell{0.049}{} & \supcell{\textbf{0.042}}{\supbetter{}} \\
\bottomrule
\end{tabular*}
\endgroup
\end{table}

\section{Training pipeline and stages}
\label{sec:suppl_train}

\paragraph{Training phases.}
The bidirectional model (stage (i) in \cref{sec:distill}) is trained from Cosmos~3 for 11K iterations in four phases, each adding a higher resolution or new domains while keeping the model and optimizer states (\cref{tab:suppl_train_stages}).
Training begins with street data so that the model first adapts to our conditions close to the driving prior of Cosmos~3, before aerial views, whose camera motion differs strongly from this prior, are introduced.
Each GPU draws all of its samples from a single source, so the data mixture of each phase is determined by the number of GPUs assigned to each source.

\begin{table}[t]
\centering
\caption{\textbf{Training phases of the bidirectional model.} Share of samples from each source (\%, given by the number of GPUs assigned to the source out of 24) and the history degradation used. RF: Resampling-Forcing~\cite{guo2025end}.}
\label{tab:suppl_train_stages}
\begingroup
\footnotesize
\setlength{\tabcolsep}{2.5pt}
\renewcommand{\arraystretch}{1.1}
\begin{tabular*}{\linewidth}{@{\extracolsep{\fill}}lcccc@{}}
\toprule
Phase & 1 & 2 & 3 & 4 \\
\midrule
Iterations & 0--4K & 4--7K & 7--8.5K & 8.5--11K \\
Resolution & 480p & 720p & 720p & 720p \\
\midrule
Map Street & 41.7 & 41.7 & 29.2 & 20.8 \\
CARLA & 41.7 & 41.7 & 12.5 & 12.5 \\
Waymo & 16.7 & 16.7 & 8.3 & 8.3 \\
Map Aerial & -- & -- & 33.3 & 20.8 \\
City-Mesh & -- & -- & 16.7 & 8.3 \\
Aerial-to-ground & -- & -- & -- & 29.2 \\
\midrule
History degradation & -- & RF & RF & RF / Helios~\cite{yuan2026helios} \\
\bottomrule
\end{tabular*}
\endgroup
\end{table}

\paragraph{Aerial-to-ground samples.}
Each aerial-to-ground sample is a 77-frame window of a longer clip, mostly taken where the altitude changes: near the start (30\%), the end (35\%), or the middle (25\%) of the descent.
To match what retrieval provides at inference, references are taken only near the starting altitude of the descent (at least 75\% of it) or at street level (at most 5\,m above the ground), and never at intermediate altitudes.
Aerial references along the path, up to two behind and two ahead of the camera, are used both for warping and as reference tokens, whereas side views and up to four street images are used only as reference tokens, since warping a street image into a high viewpoint is unreliable.
Street references and the lookahead are provided only to windows that end within about 5\,s of landing; the lookahead is then the street view at the landing point, which indicates where the descent ends, and it is dropped with probability 0.1 instead of 0.3.

\paragraph{Optimization.}
The model is trained with the rectified-flow objective of Cosmos~3, which regresses the velocity on the noised target latents only, with timesteps sampled from a shifted logit-normal distribution.
We use AdamW~\cite{loshchilov2017decoupled} with fp32 master weights, $\beta = (0.9, 0.999)$, and a weight decay of $10^{-3}$; the base learning rate is $4.3\times10^{-5}$, with 1K warm-up iterations followed by slow linear decay, and gradients are clipped at a norm of 0.1.
Training uses bfloat16, fully sharded data parallelism~\cite{zhao2023pytorch}, and full activation checkpointing on 24 H100 GPUs, with up to 77,824 tokens (four 720p clips) packed per GPU.
We evaluate a power-function EMA of the weights with a rate of 0.1.

\paragraph{Reference augmentation and captions.}
To prevent the model from simply copying the colors of the references, each reference is recolored with probability 0.1 for street data and 0.2 for aerial data.
The recoloring changes only the colors, not the shapes or sharpness, within mild ranges: saturation $\times[0.75, 1.30]$, hue $\pm6^\circ$, brightness $\pm18$ intensity levels, contrast and gamma $\times[0.88, 1.15]$, and conversion to grayscale with probability 0.08.
For street and aerial clips, every generation window has its own caption, written by a VLM~\cite{team2026gemma} in the structured format of the official Cosmos~3 examples~\cite{agarwal2026cosmos3}; aerial-to-ground windows instead use one of four fixed prompts chosen by their altitude change (descending, ascending, aerial, or street).

\paragraph{Conditioning dropout.}
Following SWM1, the caption and all references are each dropped with probability 0.2, which enables classifier-free guidance and generation with missing conditions.
The lookahead is dropped with probability 0.44 for street panoramas and CARLA, 0.2 for Waymo, 0.3 for aerial data, and 0.1 for aerial-to-ground data.
The camera motion is never dropped.

\paragraph{History degradation.}
During teacher forcing the model conditions on a clean history, whereas at inference it conditions on its own generated frames; we therefore degrade the one or two history latents of each sample.
Resampling-Forcing~\cite{guo2025end} adds noise to the history at a random, mostly low level and removes it with the current model in a single step without gradients, so the history contains the kind of errors the model itself makes.
Helios-style corruption~\cite{yuan2026helios} applies generic degradations in latent space, namely noise, brightness changes, and blur, so that the model learns not to rely blindly on its history.
In the last phase, each sample is degraded by Resampling-Forcing with probability 0.6 and by Helios-style corruption otherwise.

\paragraph{Causal distillation.}
Stages (ii)--(iv) in \cref{sec:distill} follow Causal-Forcing++~\cite{zhao2026causal} and Ahmad et al.~\cite{ahmad2026interactive}. We use the 720p data mixture and history degradation of the last phase.
Causal TF applies block-causal attention to blocks of three latents (12 frames).
TF-dCM distills the causal TF model into a 4-step sampler with timesteps $\{1, 0.968, 0.909, 0.769\}$ by discrete consistency distillation~\cite{song2023consistency}.
Finally, SF-DMD~\cite{huang2026self} generates with the student on its own history in the KV cache and trains it by distribution matching distillation~\cite{yin2024one}, using the bidirectional model as both the real score (guidance scale 5) and the initial fake score, with a learning rate of $10^{-6}$; we use the checkpoint after 3K iterations.

\section{Benchmarks and metrics}
\label{sec:suppl_bench}
\begin{figure*}[t]
\centering
\includegraphics[width=\linewidth]{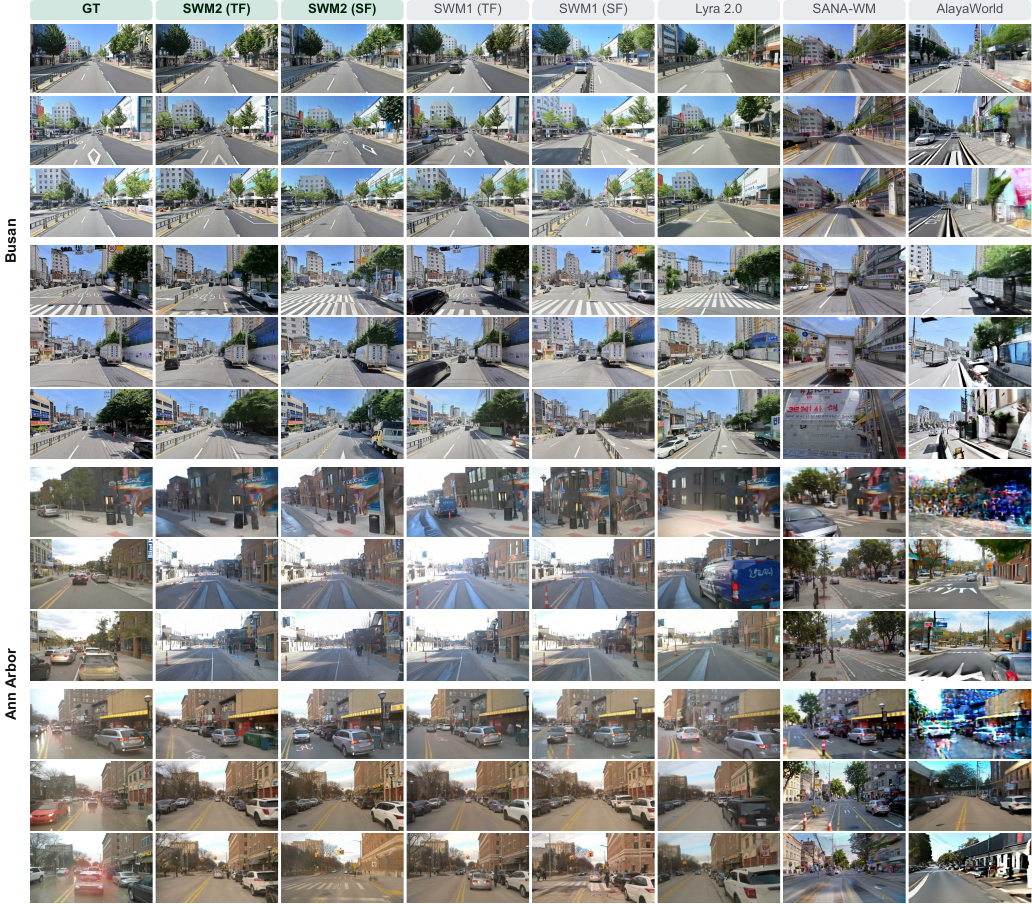}
\caption{\textbf{Qualitative comparisons on the street benchmark} (Busan and Ann Arbor) with all baselines. Each block shows three frames of one sequence; the ground truth is shown for reference only.}
\label{fig:suppl_qual_street}
\end{figure*}

\begin{figure*}[t]
\centering
\includegraphics[width=\linewidth]{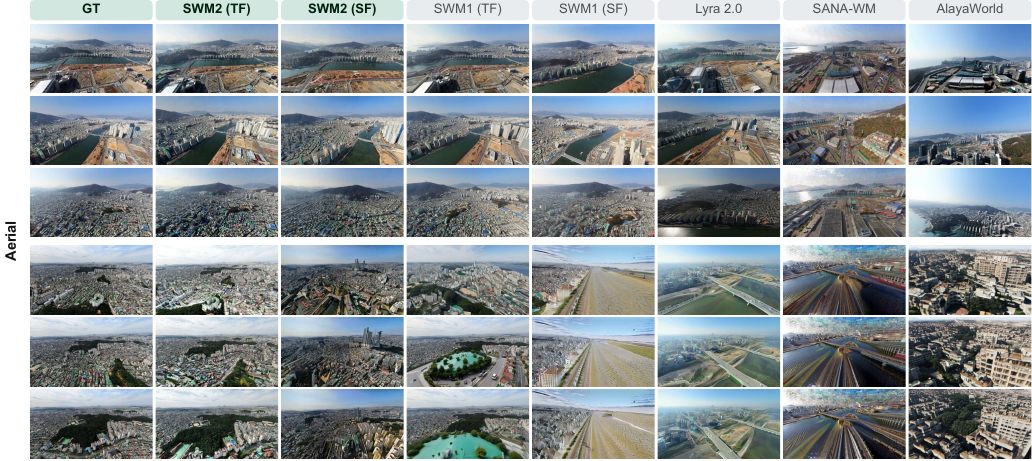}
\caption{\textbf{Qualitative comparisons on the aerial benchmark} with all baselines. Each block shows three frames of one sequence.}
\label{fig:suppl_qual_aerial}
\end{figure*}

\paragraph{Street benchmark.}
We use Busan-City-Bench and Ann-Arbor-City-Bench from SWM1~\cite{seo2026grounding} without changing their evaluation sequences or reference protocol.
Each contains 30 sequences of 365 frames; Ann Arbor uses MARS captures~\cite{li2024multiagent,seo2026grounding}, and reference images exclude the evaluated sequence.

\paragraph{Aerial benchmark.}
We construct 20 trajectories with reference images mainly from panoramas unseen in training.
Beyond straight, constant-speed flights, they vary altitude and path shape and combine acceleration, deceleration, turns, and changes in viewing direction; sparse-reference trajectories place references hundreds of meters from the targets.
Held-out real keyframes serve as image-level targets.
We also evaluate on MatrixCity-Bench (\cref{sec:suppl_matrixcity}).

\paragraph{Simulation benchmark.}
The 66 scenarios cover local and scene-wide changes, from fires, landslides, earthquakes, sinkholes, and typhoons to weather, lighting, vegetation, and urban structures, including both events that develop over time and persistent changes.
To vary the style and quality of drafts and captions, we use a proprietary pipeline, Gemini 3 Pro~\cite{deepmind2025gemini3image} drafts with Claude Opus 5.5~\cite{anthropic2026opus55} captions, and an open-source one, Qwen-Image-2.1~\cite{qwen2026image} drafts with Gemma~4~\cite{team2026gemma} captions.
All methods are evaluated on the same scenarios and camera trajectories, with the conditions adapted to their supported inputs (\cref{sec:external_app}).

\begin{table*}[t]
\begingroup
\definecolor{BenchGain}{RGB}{0,119,78}
\definecolor{BenchLoss}{RGB}{186,45,45}
\newcommand{\benchbetter}{\textcolor{BenchGain}{\ensuremath{\scriptscriptstyle\blacktriangle}}}
\newcommand{\benchworse}{\textcolor{BenchLoss}{\ensuremath{\scriptscriptstyle\blacktriangledown}}}
\centering
\small
\setlength{\tabcolsep}{4pt}
\renewcommand{\arraystretch}{1.08}
\caption{\textbf{Street results by city (Busan / Ann Arbor).} These values underlie the macro-averages in \cref{tab:multidomain}. mDINO uses static patches on targets shared by all evaluated methods. Lyra~2.0 and AlayaWorld denote their reference-conditioned variants (\cref{sec:external_app}).}
\label{tab:street_cities}
\resizebox{\textwidth}{!}{%
\begin{tabular}{@{}lrrrrrrr@{}}
\toprule
Method & FID $\downarrow$ & FVD $\downarrow$ & Img.Q. $\uparrow$ & CamErr $\downarrow$ & mPSNR $\uparrow$ & mLPIPS $\downarrow$ & mDINO $\uparrow$ \\
\midrule
Yume 1.5~\cite{mao2025yume} & 57.82 / 87.99 & 429.14 / 993.67 & 0.731 / 0.613 & 0.2562 / 0.5504 & 12.16 / 13.89 & 0.6419 / 0.5987 & 0.463 / 0.416 \\
Aether~\cite{zhu2025aether} & 140.53 / 138.91 & 1064.35 / 1227.18 & 0.551 / 0.510 & 0.1008 / 0.2512 & 11.20 / 13.06 & 0.6335 / 0.5940 & 0.399 / 0.400 \\
DeepVerse~\cite{chen2025deepverse} & 125.72 / 181.36 & 830.47 / 1502.13 & 0.529 / 0.460 & 0.1507 / 0.6648 & 12.47 / 13.45 & 0.6227 / 0.6768 & 0.406 / 0.306 \\
Lingbot~\cite{team2026advancing} & 66.59 / 63.49 & 694.36 / 1039.44 & 0.752 / 0.597 & 0.1470 / 0.4852 & 10.48 / 12.57 & 0.6447 / 0.5987 & 0.445 / 0.444 \\
FantasyWorld~\cite{dai2026fantasyworld} & 87.44 / 78.29 & 706.47 / 917.61 & 0.626 / 0.489 & 0.1806 / 0.4582 & 10.01 / 11.97 & 0.6538 / 0.5516 & 0.440 / 0.460 \\
Lyra 2.0~\cite{shen2026lyra} & 30.13 / 39.18 & 425.61 / 539.73 & 0.783 / 0.611 & 0.0295 / 0.2499 & 13.26 / 13.83 & 0.4994 / 0.5325 & 0.578 / 0.489 \\
SANA-WM~\cite{zhu2026sana} & 47.41 / 57.71 & 544.18 / 789.93 & 0.758 / 0.718 & 0.0871 / 0.2714 & 12.35 / 12.61 & 0.6209 / 0.6514 & 0.498 / 0.457 \\
AlayaWorld~\cite{team2026alayaworld} & 45.75 / 52.12 & 503.28 / 973.48 & 0.763 / 0.558 & 0.0887 / 0.2811 & 11.23 / 13.22 & 0.6373 / 0.5680 & 0.503 / 0.483 \\
\midrule
SWM1 (SF)~\cite{seo2026grounding} & 33.84 / 46.24 & 338.48 / 784.42 & 0.766 / 0.574 & 0.0552 / 0.4092 & 13.72 / 14.37 & 0.4562 / 0.5340 & 0.603 / 0.496 \\
\textbf{SWM2 (SF)} & 29.92 / 47.38 & 272.44 / 572.95 & 0.790 / 0.706 & 0.0265 / 0.2307 & 13.51 / 15.54 & 0.4799 / 0.5369 & 0.630 / 0.540 \\
\midrule
SWM1 (TF)~\cite{seo2026grounding} & 33.08 / 39.62 & 331.07 / 692.54 & 0.785 / 0.645 & 0.0288 / 0.1894 & 13.93 / 15.26 & 0.4143 / 0.4497 & 0.700 / 0.580 \\
\textbf{SWM2 (TF)} & 24.93 / 43.61 & 193.55 / 550.76 & 0.785 / 0.658 & 0.0221 / 0.2004 & 14.36 / 15.33 & 0.3766 / 0.4754 & 0.728 / 0.593 \\
\bottomrule
\end{tabular}}
\endgroup
\end{table*}

\paragraph{Generation metrics.}
We report FID, FVD, VBench image quality, and camera-following error~\cite{zheng2024cami2v, li2025vmem}, together with PSNR, LPIPS, and DINOv2 similarity~\cite{oquab2023dinov2} for scene fidelity.
Street results average the separately computed Busan and Ann Arbor scores (\cref{tab:street_cities}).
Following SWM1, mPSNR, mLPIPS, and mDINO exclude transient objects; mDINO pools static patches on targets shared by all methods.
Aerial image metrics compare full frames with held-out real keyframes.

\paragraph{Simulation metrics.}
We adapt the evaluation dimensions of MoviEdit~\cite{lee2026moviedit} to camera-controlled simulation.
The ten metrics below follow the column names, order, and groups in \cref{tab:suppl_simulation_full}, which underlie the radars in \cref{fig:simul_bench}.
Gemma~4~\cite{team2026gemma} provides binary judgments for Success, Fidelity, Visibility, Prompt alignment, and Persistence; these scores average applicable yes/no responses, excluding uncertain judgments.

\noindent\textit{Simulation.}
\textbf{Success} directly judges whether the requested event occurs, looks plausible, and persists.
\textbf{Fidelity} measures agreement with the simulation draft, whereas \textbf{Visibility} checks whether the requested change is visible relative to the original scene.
\textbf{Prompt alignment} measures alignment with the scenario caption.
Success and Prompt alignment use six frames sampled over the video; Fidelity compares four generated frames per eligible chunk with an edited reference, and Visibility uses four original/generated frame pairs.
\textbf{Localization} measures the DINOv2 patch-similarity gain inside the event region, $\cos(G,E)-\cos(G,D)$, where $G$ is the generated video and $D,E$ are the original-reference and simulation-draft warps at the requested cameras.
It is evaluated only where an event region is defined.

\noindent\textit{Temporal consistency.}
\textbf{Persistence} checks whether the event disappears or reverts across successive eligible chunks, using one frame per chunk and requiring at least two chunks.
\textbf{Motion fidelity} uses CoTracker3~\cite{karaev2025cotracker3} to track a $20\times20$ grid in the generated and unmodified original videos, averaging the cosine similarity of displacement directions where both tracks are visible and moving.
The grid covers the event bounding box for local changes and the full frame for global changes; this metric measures retention of source motion.

\noindent\textit{Preservation.}
\textbf{DINO} measures DINOv2 patch-cosine similarity between $G$ and $D$ outside the event mask, while \textbf{LPIPS} measures perceptual distance outside the dilated mask.
Both use valid warp coverage; without a local mask, the full valid region is evaluated.
Generated frames are first aligned to $D$ with a SIFT-based similarity transform~\cite{lowe2004distinctive}, using identity when registration fails.

\noindent\textit{Quality.}
\textbf{NIQE}~\cite{mittal2012making} measures reference-free image quality and is averaged over frames; lower is better.

Each radar axis uses a fixed display range across models, with better scores farther outward.
\Cref{tab:suppl_simulation_full} reports raw scores and the radar center-to-rim limits, which are display ranges rather than theoretical metric bounds.

\begin{table*}[t]
\centering
\caption{\textbf{Full simulation benchmark scores underlying \cref{fig:simul_bench}a,b.} All methods use the same 66 scenarios; localization and event persistence are averaged over applicable samples. Values are unnormalized, with metric directions shown in the header. The last row gives radar center-to-rim display limits, not theoretical metric bounds.}
\label{tab:suppl_simulation_full}
\vspace{-0.3cm}
\begingroup
\footnotesize
\setlength{\tabcolsep}{0.8pt}
\renewcommand{\arraystretch}{1.15}
\begin{tabular*}{\textwidth}{@{\extracolsep{\fill}}l*{10}{c}@{}}
\toprule
\multirow{2}{*}{Model} & \multicolumn{5}{c}{Simulation} & \multicolumn{2}{c}{Temporal consistency} & \multicolumn{2}{c}{Preservation} & Quality \\
\cmidrule(lr){2-6}\cmidrule(lr){7-8}\cmidrule(lr){9-10}\cmidrule(l){11-11}
 & {\scriptsize Success $\uparrow$} & {\scriptsize Fidelity $\uparrow$} & {\scriptsize Visibility $\uparrow$} & {\scriptsize Prompt align. $\uparrow$} & {\scriptsize Localization $\uparrow$} & {\scriptsize Persistence $\uparrow$} & {\scriptsize Motion fidelity $\uparrow$} & {\scriptsize DINO $\uparrow$} & {\scriptsize LPIPS $\downarrow$} & {\scriptsize NIQE $\downarrow$} \\
\midrule
\multicolumn{11}{@{}l}{\textit{Open-source baselines}} \\

SWM1~\cite{seo2026grounding} & 0.318 & 0.250 & 0.470 & 0.424 & -0.144 & 0.093 & 0.782 & 0.649 & 0.304 & 2.936 \\
Cosmos~3 Sim-Transfer~\cite{agarwal2026cosmos3} & 0.227 & 0.098 & 0.333 & 0.242 & -0.120 & 0.250 & 0.945 & 0.590 & 0.402 & 2.743 \\
Cosmos~3 I2V~\cite{agarwal2026cosmos3} & 0.697 & 0.538 & 0.742 & 0.803 & -0.004 & 0.500 & 0.387 & 0.425 & 0.520 & 2.527 \\
Lucy~\cite{decart2025lucyedit} & 0.182 & 0.144 & 0.447 & 0.364 & -0.152 & 0.140 & 0.957 & 0.638 & 0.348 & 3.342 \\
SANA-Streaming~\cite{zhao2026sana} & 0.045 & 0.000 & 0.023 & 0.045 & -0.178 & 0.047 & 0.950 & 0.653 & 0.348 & 3.158 \\
Wan-Edit~\cite{li2025five} & 0.076 & 0.008 & 0.091 & 0.091 & -0.181 & 0.070 & 0.968 & 0.675 & 0.290 & 2.486 \\
\midrule
\multicolumn{11}{@{}l}{\textit{Proprietary baselines}} \\
Gemini Omni 1.2 Flash~\cite{google2026geminiomni} & 0.955 & 0.848 & 0.977 & 0.970 & 0.057 & 0.932 & 0.735 & 0.486 & 0.472 & 2.930 \\
Luma Ray3.2~\cite{luma2026ray} & 0.894 & 0.818 & 0.932 & 0.970 & 0.078 & 0.864 & 0.667 & 0.591 & 0.389 & 2.713 \\
HappyHorse~1.1 R2V~\cite{alibaba2026happyhorse} & 0.894 & 0.803 & 0.932 & 0.955 & 0.048 & 0.841 & 0.783 & 0.584 & 0.399 & 3.098 \\
\midrule
SWM2 & 0.833 & 0.811 & 0.917 & 0.879 & 0.020 & 0.818 & 0.855 & 0.631 & 0.348 & 2.550 \\
\midrule
\textcolor{gray}{\scriptsize Radar center $\to$ rim} & \textcolor{gray}{\scriptsize $0\mathord{\to}1$} & \textcolor{gray}{\scriptsize $0\mathord{\to}1$} & \textcolor{gray}{\scriptsize $0\mathord{\to}1$} & \textcolor{gray}{\scriptsize $0\mathord{\to}1$} & \textcolor{gray}{\scriptsize $-0.25\mathord{\to}0.15$} & \textcolor{gray}{\scriptsize $0\mathord{\to}1$} & \textcolor{gray}{\scriptsize $0\mathord{\to}1$} & \textcolor{gray}{\scriptsize $0.35\mathord{\to}0.75$} & \textcolor{gray}{\scriptsize $0.55\mathord{\to}0.25$} & \textcolor{gray}{\scriptsize $3.8\mathord{\to}2.3$} \\
\bottomrule
\end{tabular*}
\vspace{-0.3cm}
\endgroup
\end{table*}

\subsection{Baseline conditioning}
\label{sec:external_app}
We evaluate three proprietary video generators, Gemini Omni~1.2 Flash~\cite{google2026geminiomni}, Luma Ray3.2~\cite{luma2026ray}, and HappyHorse~1.1 R2V~\cite{alibaba2026happyhorse}, through their public APIs (November 2026).
None accepts structured conditioning, so each receives the same simulation drafts through the richest interface it supports and the same free-text caption, which Gemma~4~\cite{team2026gemma} writes from the simulation conditions to describe the scene, the event onset, and its progression, followed only by the instructions each API requires.
Luma Ray3.2 pins the drafts as keyframes at the same timestamps that SWM2 conditions on.
Gemini Omni 1.2 Flash takes up to six reference images and the warped conditioning video. We time-compress this video from 5s to its 3s limit and state this in the prompt.
HappyHorse~1.1 R2V takes up to nine reference images, each cited as \texttt{[Image $n$]} in the prompt.

\paragraph{Reference retrieval for Lyra~2.0 and AlayaWorld.}
Lyra~2.0~\cite{shen2026lyra} and AlayaWorld~\cite{team2026alayaworld} do not retrieve references explicitly, but both keep a spatial memory of posed views that is warped into the upcoming target cameras and injected as conditioning.
We use this memory as their reference interface.
Before each autoregressive step, the references that SWM2 reads in the overlapping generation windows are added to the memory as posed RGB-D entries, with their real-world poses and metric depths.
In Lyra~2.0 they enter the sparse 3D cache, which retrieves the entries that best cover the target cameras and encodes their warps as spatial-memory latents; in AlayaWorld they enter the spatial memory bank, from which sources are retrieved by camera distance and coverage.
Both models expect translations in the unit of their own depth estimate, so the camera trajectory and the reference poses and depths are rescaled by the ratio between that estimate and the metric depth of the first frame.
The network weights and attention are unchanged.
The references improve most metrics in both domains (\cref{tab:suppl_ref_baselines}), so \cref{tab:multidomain} reports the reference-conditioned variants.

\begin{table*}[t]
\centering
\small
\setlength{\tabcolsep}{3pt}
\renewcommand{\arraystretch}{1.08}
\caption{\textbf{Lyra~2.0 and AlayaWorld with and without explicit reference retrieval.} Metrics as in \cref{tab:multidomain}; street scores average Busan and Ann Arbor. \supbetter{} / \supworse{} mark improvements / regressions from leveraging the references.}
\vspace{-0.3cm}
\label{tab:suppl_ref_baselines}
\resizebox{\linewidth}{!}{%
\begin{tabular}{@{}llccccccc@{\hspace{10pt}}ccccccc@{}}
\toprule
& & \multicolumn{7}{c}{Street domain} & \multicolumn{7}{c}{Aerial domain} \\
\cmidrule(lr){3-9}\cmidrule(l){10-16}
Method & Refs & FID $\downarrow$ & FVD $\downarrow$ & Img.Q. $\uparrow$ & CamErr $\downarrow$ & mPSNR $\uparrow$ & mLPIPS $\downarrow$ & mDINO $\uparrow$ & FID $\downarrow$ & FVD $\downarrow$ & Img.Q. $\uparrow$ & CamErr $\downarrow$ & PSNR $\uparrow$ & LPIPS $\downarrow$ & DINO $\uparrow$ \\
\midrule
\multirow{2}{*}{Lyra 2.0~\cite{shen2026lyra}} & -- & \supcell{43.18}{} & \supcell{519.70}{} & \supcell{0.719}{} & \supcell{0.1523}{} & \supcell{13.14}{} & \supcell{0.5537}{} & \supcell{0.503}{} & \supcell{77.66}{} & \supcell{487.92}{} & \supcell{0.737}{} & \supcell{0.0641}{} & \supcell{13.46}{} & \supcell{0.4735}{} & \supcell{0.587}{} \\
 & \checkmark & \supcell{34.66}{\supbetter{}} & \supcell{482.67}{\supbetter{}} & \supcell{0.697}{\supworse{}} & \supcell{0.1397}{\supbetter{}} & \supcell{13.55}{\supbetter{}} & \supcell{0.5159}{\supbetter{}} & \supcell{0.533}{\supbetter{}} & \supcell{56.84}{\supbetter{}} & \supcell{346.52}{\supbetter{}} & \supcell{0.741}{\supbetter{}} & \supcell{0.0556}{\supbetter{}} & \supcell{13.75}{\supbetter{}} & \supcell{0.4379}{\supbetter{}} & \supcell{0.619}{\supbetter{}} \\
\midrule
\multirow{2}{*}{AlayaWorld~\cite{team2026alayaworld}} & -- & \supcell{51.54}{} & \supcell{725.17}{} & \supcell{0.648}{} & \supcell{0.2276}{} & \supcell{11.78}{} & \supcell{0.6035}{} & \supcell{0.485}{} & \supcell{101.90}{} & \supcell{661.18}{} & \supcell{0.741}{} & \supcell{0.3500}{} & \supcell{12.35}{} & \supcell{0.5319}{} & \supcell{0.530}{} \\
 & \checkmark & \supcell{48.94}{\supbetter{}} & \supcell{738.38}{\supworse{}} & \supcell{0.660}{\supbetter{}} & \supcell{0.1849}{\supbetter{}} & \supcell{12.22}{\supbetter{}} & \supcell{0.6027}{\supbetter{}} & \supcell{0.493}{\supbetter{}} & \supcell{93.67}{\supbetter{}} & \supcell{643.91}{\supbetter{}} & \supcell{0.744}{\supbetter{}} & \supcell{0.2172}{\supbetter{}} & \supcell{12.45}{\supbetter{}} & \supcell{0.5252}{\supbetter{}} & \supcell{0.535}{\supbetter{}} \\
\bottomrule
\end{tabular}}
\end{table*}

\begingroup
\makeatletter
\setlength{\@fptop}{0pt}
\setlength{\@dblfptop}{0pt}
\setlength{\@fpsep}{8pt}
\setlength{\@dblfpsep}{8pt}
\makeatother
\captionsetup[figure]{skip=5pt}
\section{Additional results}
\label{sec:suppl_more}

\begin{table}[t]
\centering
\caption{\textbf{MatrixCity-Bench} (33 trajectories, 208 held-out keyframes). \supbetter{} / \supworse{} mark improvements / regressions relative to SWM1 under the same setting. \textbf{Bold} and \underline{underline} mark the best and second-best scores.}
\vspace{-0.3cm}
\label{tab:suppl_matrixcity}
\begingroup
\footnotesize
\setlength{\tabcolsep}{2pt}
\renewcommand{\arraystretch}{1.08}
\resizebox{\linewidth}{!}{%
\begin{tabular}{@{}lccccccc@{}}
\toprule
Method & FID $\downarrow$ & FVD $\downarrow$ & Img.Q. $\uparrow$ & CamErr $\downarrow$ & PSNR $\uparrow$ & LPIPS $\downarrow$ & DINO $\uparrow$ \\
\midrule
Yume 1.5~\cite{mao2025yume} & \supcell{243.18}{} & \supcell{1356.9}{} & \supcell{0.668}{} & \supcell{1.040}{} & \supcell{13.97}{} & \supcell{0.715}{} & \supcell{0.313}{} \\
SANA-WM~\cite{zhu2026sana} & \supcell{171.54}{} & \supcell{803.9}{} & \supcell{0.613}{} & \supcell{0.435}{} & \supcell{13.95}{} & \supcell{0.686}{} & \supcell{0.347}{} \\
AlayaWorld~\cite{team2026alayaworld} & \supcell{183.00}{} & \supcell{816.3}{} & \supcell{0.689}{} & \supcell{0.337}{} & \supcell{14.43}{} & \supcell{0.673}{} & \supcell{0.383}{} \\
Lyra 2.0~\cite{shen2026lyra} & \supcell{\underline{108.46}}{} & \supcell{\underline{454.8}}{} & \supcell{0.720}{} & \supcell{\textbf{0.145}}{} & \supcell{\underline{14.98}}{} & \supcell{\underline{0.560}}{} & \supcell{\underline{0.470}}{} \\
\midrule
SWM1 (SF)~\cite{seo2026grounding} & \supcell{230.23}{} & \supcell{1640.3}{} & \supcell{0.711}{} & \supcell{1.458}{} & \supcell{14.17}{} & \supcell{0.621}{} & \supcell{0.277}{} \\
\rowcolor{SupRow}
\textbf{SWM2 (SF)} & \supcell{155.39}{\supbetter{}} & \supcell{728.9}{\supbetter{}} & \supcell{\underline{0.760}}{\supbetter{}} & \supcell{0.703}{\supbetter{}} & \supcell{14.01}{\supworse{}} & \supcell{0.641}{\supworse{}} & \supcell{0.379}{\supbetter{}} \\
\midrule
SWM1 (TF)~\cite{seo2026grounding} & \supcell{182.38}{} & \supcell{825.4}{} & \supcell{0.742}{} & \supcell{0.842}{} & \supcell{14.05}{} & \supcell{0.688}{} & \supcell{0.363}{} \\
\rowcolor{SupRow}
\textbf{SWM2 (TF)} & \supcell{\textbf{105.08}}{\supbetter{}} & \supcell{\textbf{406.4}}{\supbetter{}} & \supcell{\textbf{0.768}}{\supbetter{}} & \supcell{\underline{0.212}}{\supbetter{}} & \supcell{\textbf{15.09}}{\supbetter{}} & \supcell{\textbf{0.552}}{\supbetter{}} & \supcell{\textbf{0.528}}{\supbetter{}} \\
\bottomrule
\end{tabular}}
\endgroup
\end{table}

\begin{table}[t]
\centering
\caption{\textbf{Backbone comparison on the aerial benchmark} after 2K iterations under matched training settings. \supbetter{} / \supworse{} mark improvements / regressions relative to Cosmos-Predict~2.5 2B~\cite{ali2025world}.}
\label{tab:suppl_backbone}
\begingroup
\footnotesize
\setlength{\tabcolsep}{2pt}
\renewcommand{\arraystretch}{1.08}
\resizebox{\linewidth}{!}{%
\begin{tabular}{@{}lccccccc@{}}
\toprule
Backbone & FID $\downarrow$ & FVD $\downarrow$ & Img.Q. $\uparrow$ & CamErr $\downarrow$ & PSNR $\uparrow$ & LPIPS $\downarrow$ & DINO $\uparrow$ \\
\midrule
Cosmos-Predict~2.5 2B & \supcell{87.38}{} & \supcell{453.3}{} & \supcell{0.699}{} & \supcell{0.311}{} & \supcell{\textbf{13.58}}{} & \supcell{0.478}{} & \supcell{0.581}{} \\
\rowcolor{SupRow}
\textbf{Cosmos3-Nano 16B} & \supcell{\textbf{64.30}}{\supbetter{}} & \supcell{\textbf{312.0}}{\supbetter{}} & \supcell{\textbf{0.749}}{\supbetter{}} & \supcell{\textbf{0.158}}{\supbetter{}} & \supcell{13.27}{\supworse{}} & \supcell{\textbf{0.456}}{\supbetter{}} & \supcell{\textbf{0.606}}{\supbetter{}} \\
\bottomrule
\end{tabular}}
\endgroup
\end{table}

\subsection{Full agent response}
\label{sec:suppl_namsan_response}
\Cref{fig:suppl_namsan_session} expands the Namsan flood example of \cref{fig:agent}, connecting geographic evidence and scenario assumptions to simulation conditions, the agent response, and generated videos.

\begin{figure*}[tp]
\centering
\includegraphics[width=\textwidth]{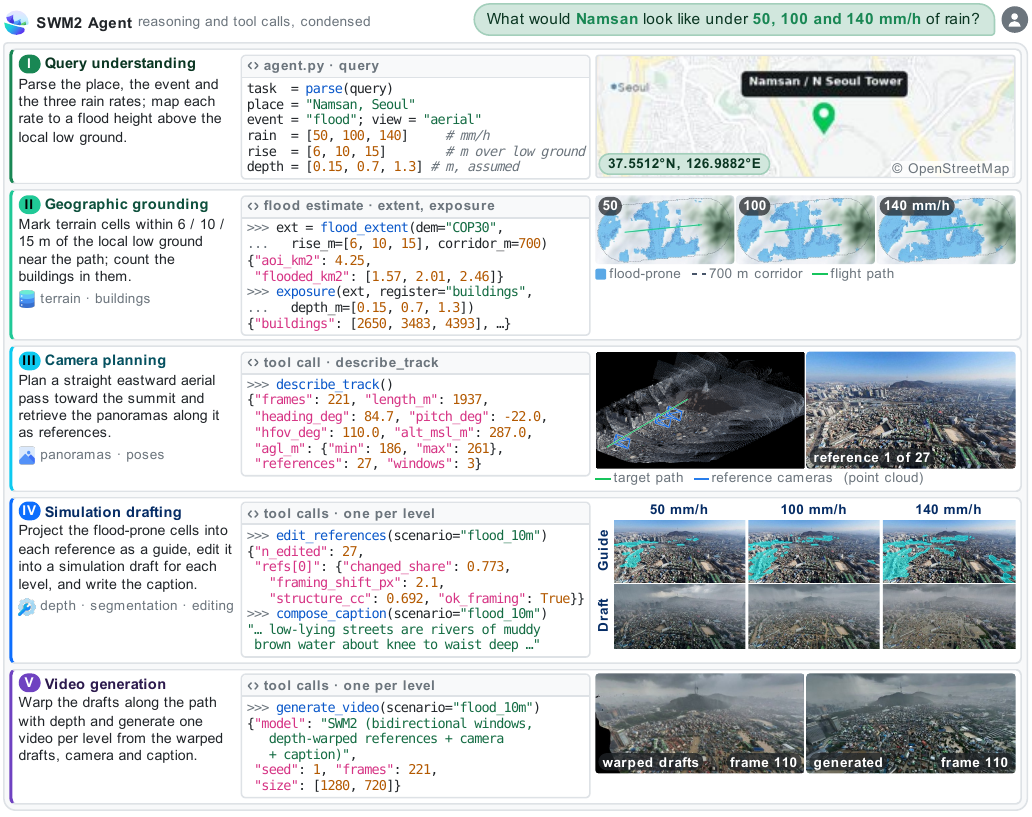}
\caption{\textbf{Full agent workflow for the Namsan flood example in \cref{fig:agent}.}
(a) Condensed reasoning and tool-call summaries connect geographic evidence, camera planning, simulation drafting, and video generation. The three rain-rate scenarios use assumed water levels.
Map data \copyright~OpenStreetMap contributors.}
\label{fig:suppl_namsan_session}
\end{figure*}

\begin{figure*}[tp]
\ContinuedFloat
\centering
\includegraphics[width=\textwidth]{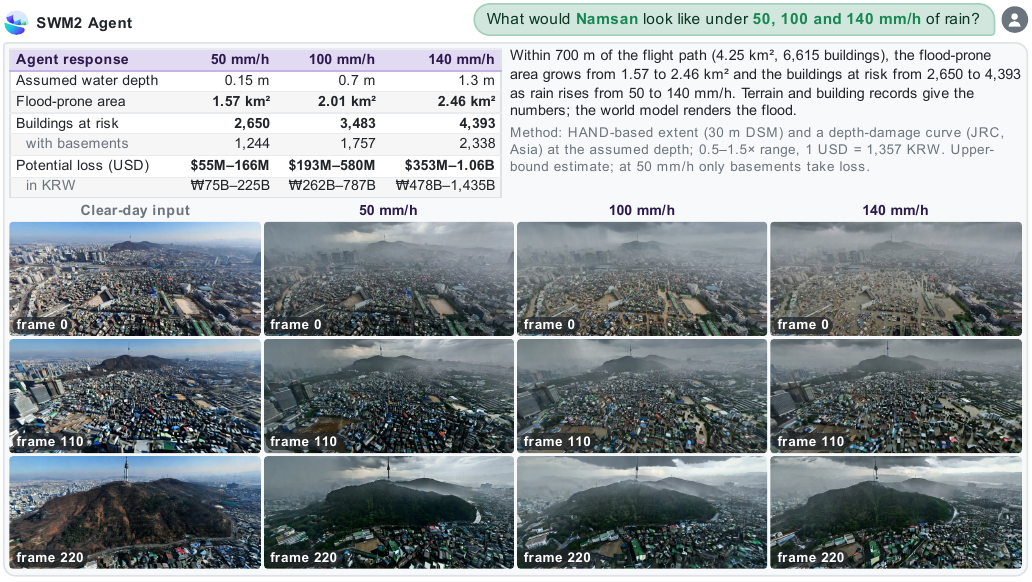}
\caption{\textbf{Namsan flood example (continued).}
(b) Agent response and generated frames for three assumed flood levels.}
\label{fig:suppl_namsan_response}
\end{figure*}

\subsection{Long-range and cross-altitude generation}
\label{sec:suppl_long_range}
\Cref{fig:suppl_long_range} shows continuous autoregressive flights over 17.3\,km and 14.7\,km routes.
\Cref{fig:suppl_aerial_to_street} shows aerial-to-ground descents generated by the same model.

\paragraph{Warp conditioning.}
At inference, we toggle only the warping input (\cref{fig:suppl_warp_long_qual}). Warping helps preserve reference-grounded appearance and structure over the rollout.

\begin{figure*}[tp]
\centering
\includegraphics[width=\textwidth]{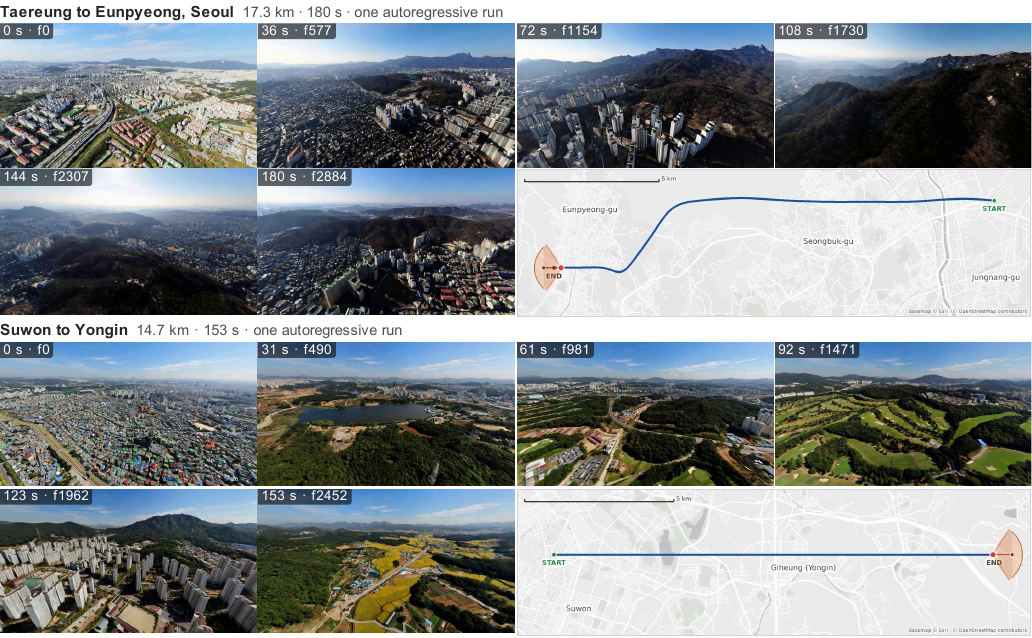}
\caption{\textbf{Long-range aerial exploration.} Two continuous autoregressive flights cover 17.3\,km in 180\,s (top) and 14.7\,km in 153\,s (bottom). Tags indicate elapsed time and source frame index; maps show the routes. Basemap \copyright~Esri, \copyright~OpenStreetMap contributors.}
\label{fig:suppl_long_range}
\end{figure*}

\begin{figure*}[tp]
\centering
\includegraphics[width=\textwidth]{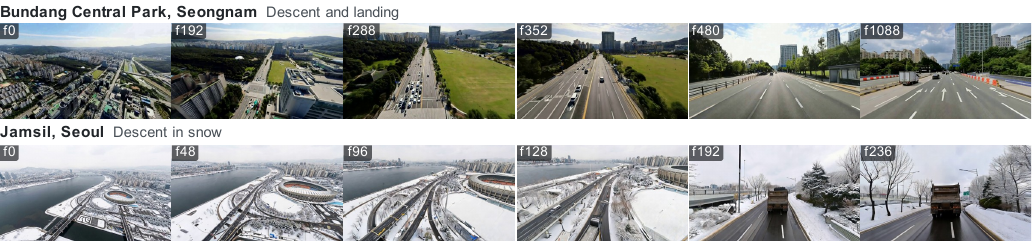}
\caption{\textbf{Aerial-to-ground generation.} The same model follows continuous descents from aerial views to street level near Bundang Central Park (top) and during snowfall in Jamsil (bottom). Tags give source frame indices.}
\label{fig:suppl_aerial_to_street}
\end{figure*}

\subsection{Additional simulation examples}
\label{sec:suppl_simulation_examples}
\Cref{fig:suppl_street_sim,fig:suppl_aerial_sim} show street-level and aerial scenarios spanning structural changes, dynamic events, and environmental conditions across several cities.

\begin{figure*}[tp]
\centering
\includegraphics[width=\textwidth]{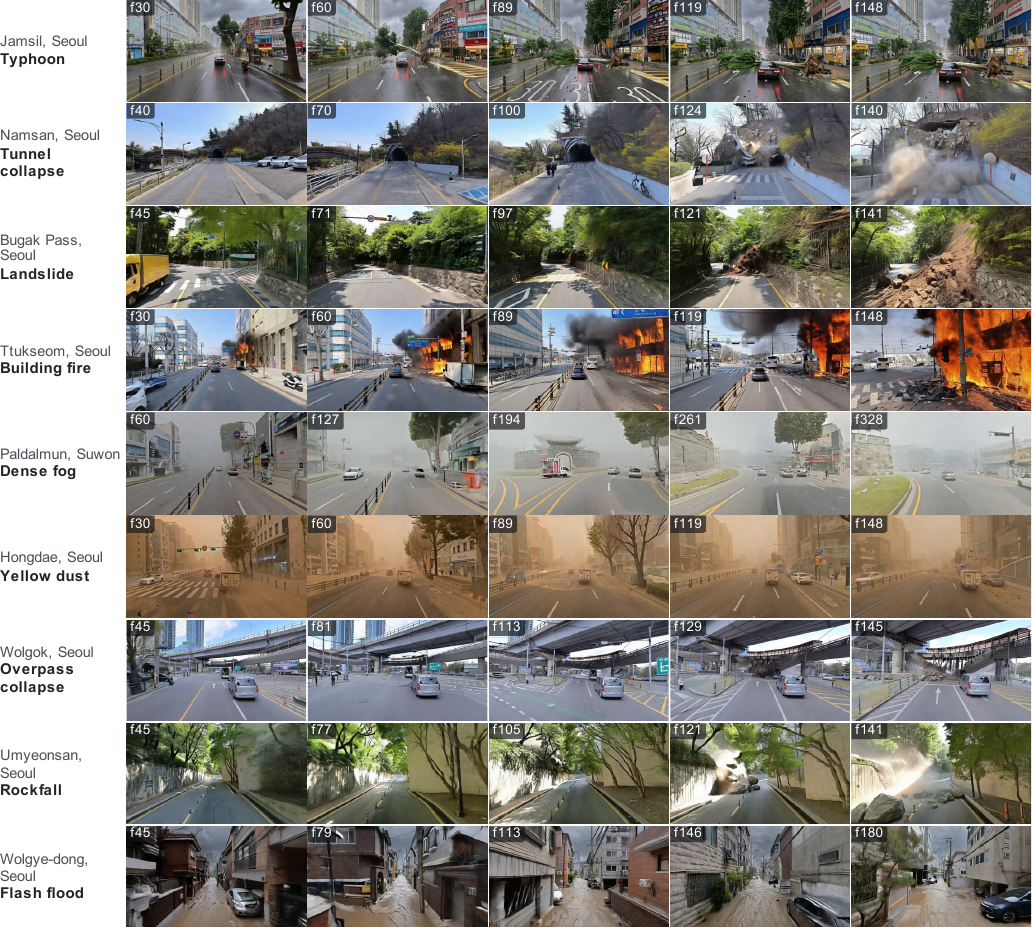}
\caption{\textbf{Street-level simulation results.} Nine scenarios include structural collapse, fire, flooding, and reduced visibility. Each row shows five time-ordered generated frames; tags give source frame indices.}
\label{fig:suppl_street_sim}
\end{figure*}

\begin{figure*}[tp]
\centering
\includegraphics[width=\textwidth]{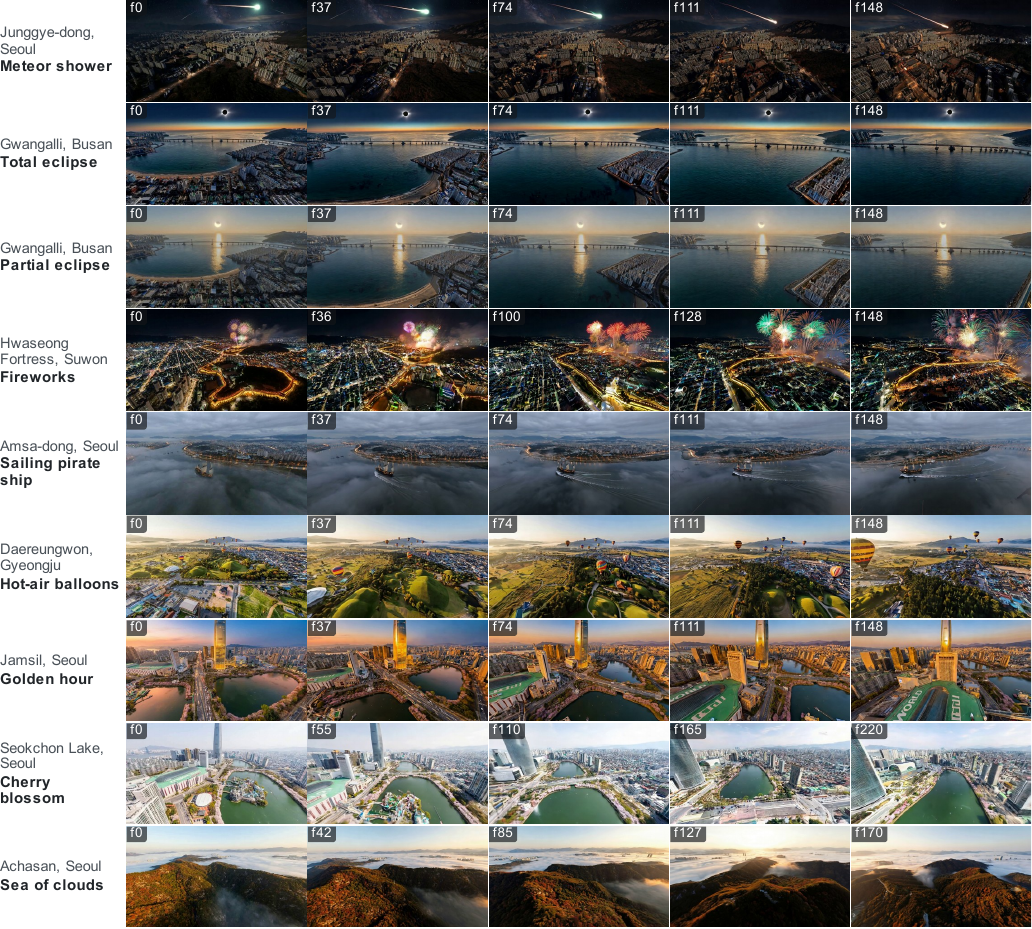}
\caption{\textbf{Aerial simulation results.} Nine scenarios across several cities include meteor showers, eclipses, fireworks, and environmental changes. Each row shows five time-ordered generated frames; tags give source frame indices.}
\label{fig:suppl_aerial_sim}
\end{figure*}

\subsection{Additional qualitative comparisons}
\label{sec:suppl_qual}
\Cref{fig:suppl_qual_street,fig:suppl_qual_aerial} show examples from the street and aerial benchmarks with all baselines, including those omitted from the main paper.

\subsection{MatrixCity benchmark}
\label{sec:suppl_matrixcity}
MatrixCity-Bench evaluates aerial generation in a synthetic city with the posed aerial photographs of MatrixCity~\cite{li2023matrixcity}, captured at 150 to 500\,m; MatrixCity is not part of our training data.
We build 33 continuous trajectories of 365 frames through the camera poses of the evaluation images.
All models receive the same first image and trajectory; the remaining 208 images are withheld and used only for scoring, and reference views lie at least 35\,m or 70\,m from the scored positions.
We report keyframe FID, FVD over the scored keyframes, image quality, the camera error re-estimated from the generated video, and PSNR, LPIPS, and DINO at the scored keyframes (\cref{tab:suppl_matrixcity}). To match MatrixCity's synthetic rendering, we apply the same RGB correction function to the outputs of all models.
SWM2 (TF) achieves the best FID, FVD, image quality, PSNR, LPIPS, and DINO, with the largest advantage at low altitudes, where large buildings occlude each other: from 150 to 250\,m, it exceeds Lyra~2.0 in DINO on 21 of 23 trajectories. Qualitative comparisons are shown in \cref{fig:suppl_matrixcity_qual}.

\begin{figure*}[tp]
\centering
\includegraphics[width=\textwidth]{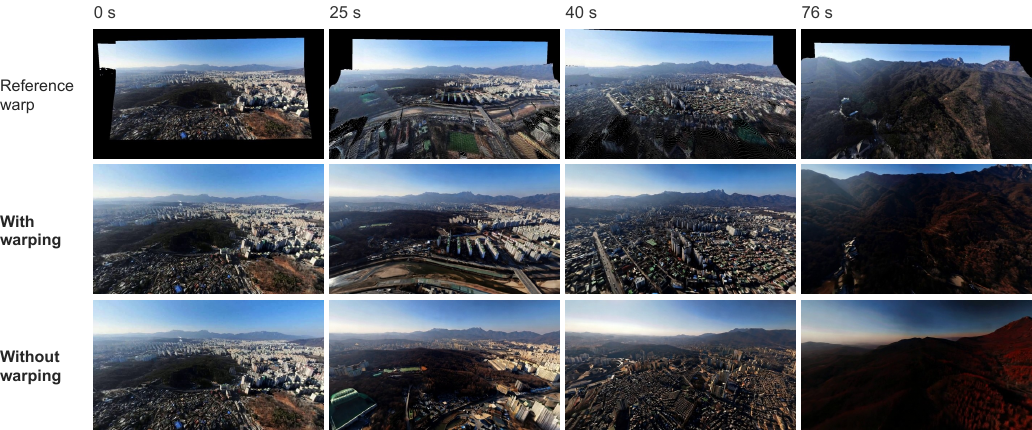}
\caption{\textbf{Warp conditioning during long aerial generation.}
Depth-warped reference views (top) are shown alongside generations with warping enabled (middle) or disabled (bottom) at inference. Both use the same trained SWM2 model, camera trajectory, reference tokens, captions, and seed.}
\label{fig:suppl_warp_long_qual}
\end{figure*}

\begin{figure*}[t]
\centering
\includegraphics[width=\linewidth]{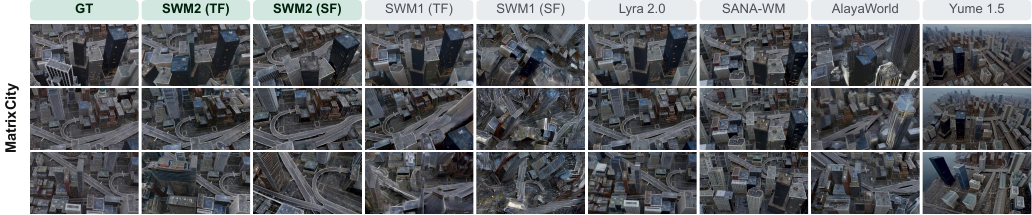}
\caption{\textbf{Qualitative results on MatrixCity~\cite{li2023matrixcity}.} Generated frames at three held-out keyframes of one trajectory (500\,m altitude); the ground truth is shown only for evaluation and is never given to the models.}
\label{fig:suppl_matrixcity_qual}
\end{figure*}

\subsection{Backbone comparison}
\label{sec:suppl_backbone}
After 2K training iterations, we compare Cosmos~3~\cite{agarwal2026cosmos3} and Cosmos-Predict~2.5 2B~\cite{ali2025world} (SWM1~\cite{seo2026grounding}) on the aerial benchmark.
Both share data, source mixture, warping, captions, training recipe, evaluation windows, depths, and sampler settings.
Cosmos-Predict~2.5 uses Pl\"ucker rays and its own text encoder; Cosmos~3 uses action tokens, SCoPE, and the height channel.
Cosmos~3 improves all metrics except PSNR and roughly halves camera error~(\cref{tab:suppl_backbone}).

\clearpage
\endgroup
\raggedbottom
\section{Additional related work}
\label{sec:suppl_related}

\noindent\textbf{Geometry-aware video generative models.}

Video generators control camera motion and scene geometry in three main ways.
Embedding-based control encodes trajectories as per-frame extrinsics~\cite{wang2024motionctrl} or Pl\"ucker ray maps~\cite{sitzmann2021light,he2025cameractrl}, and action-based conditioning, as in Cosmos~3~\cite{agarwal2026cosmos3}, encodes camera and ego-vehicle motion as action tokens via domain-aware projections.
Geometry-guided methods project depth-based point clouds into target views~\cite{yu2024viewcrafter,ren2025gen3c} or keep 3D caches and view memories of generated frames~\cite{shen2026lyra,yu2025context,li2025vmem,wu2026video}; since this geometry comes from a few input views or generated frames, anything beyond them must be imagined.
SWM1~\cite{seo2026grounding} instead retrieves real captures along the trajectory, anchoring long videos to the observed city.
ChronoEdit~\cite{wu2026chronoedit} treats an image edit as a video's last frame so that video priors keep it physically consistent.
SWM2 reverses this direction, turning retrieval into a control channel: it edits references into a simulation draft, a visual prompt~\cite{wiedemer2025video} for the world model.

\noindent\textbf{World model.}
Interactive world models generate explorable game or open-domain environments from keyboard, mouse, or camera inputs~\cite{bruce2024genie,he2025matrix}, and recent ones trigger events such as weather changes or object insertion through text or reference images~\cite{deepmind2025genie3,liao2026editworld}.
Driving world models generate ego-vehicle videos from actions, layouts, or text~\cite{hu2023gaia,gao2024vista,russell2025gaia2}, whereas reconstruction-based simulators replay and edit recorded drives~\cite{yang2023unisim}.
Aerial world models predict drone-view videos from flight motion~\cite{zhao2025airscape}, and cross-view methods synthesize ground-level scenes from satellite imagery~\cite{li2024sat2scene}, using it only as an input condition.
All operate at a single viewpoint scale, on imagined or generic scenes or individual recorded drives.
Closer to our setting, video models grounded in real cities through map layouts~\cite{deng2024streetscapes} or retrieved street-view imagery~\cite{chou2026cityrag,seo2026grounding} remain at street level and express scenarios through text or appearance conditions such as weather.
SWM2 instead covers a real metropolis from street to aerial views in one model and expresses events such as floods through simulation drafts.

\noindent\textbf{Agentic world model.}
Recent work couples LLM agents with world simulators, letting agents author worlds or act within them.
Coding agents write a world's state and rules as executable programs, leaving appearance to a video model~\cite{chen2026code,huang2026programmable}, or refine such programs against observations~\cite{wang2026code}; UrbanWorld2.0~\cite{wang2025raisecity} uses an agent to build reality-aligned 3D cities.
AgentGarten~\cite{chi2026agentgarten} agents play inside rendered code worlds and improve through written playbooks, and AW-0~\cite{liu2026agentic} plans robot skills in code alongside predicted video and actions.
These worlds, however, are games, generated cities, or tabletop workspaces, which cannot show how an event would unfold at a specific real location.
Closer to reality, ChatSim~\cite{wei2024editable} edits reconstructed driving clips through collaborating agents, and video-to-video methods~\cite{alhaija2025cosmos,geyer2024tokenflow} restyle recorded footage while preserving its structure and motion, but both stay within the captured clip.
SWM2 instead grounds its agent in a real metropolis: it reasons over city records and physical constraints, plans new routes through captured views, and drafts events for the world model to simulate.

\section{Limitations and Future Work}
\label{sec:suppl_limitations}

\paragraph{Evaluating simulation validity.}
Our benchmarks measure event realization, cityscape preservation, and temporal consistency (\cref{sec:suppl_bench}), but do not fully establish whether simulated outcomes would occur in physical reality. Urban events depend on incompletely observed stochastic factors, including drainage capacity, structural condition, and human responses. Estimates from retrieved records may therefore differ from actual outcomes. For example, solar position is independently verifiable, whereas flood extent, damage, and collapse dynamics are harder to validate accurately. Benchmarks grounded in observed historical events or established physical simulators could distinguish physical validity from visual plausibility.

\paragraph{Outdated references and records.}
Imagery and city records can become outdated as buildings and roads change. Inference-time retrieval allows SWM2 to incorporate updated evidence without retraining the backbone. Maintaining current, mutually consistent sources could improve both agent reasoning and simulation fidelity.

\paragraph{Vehicle discontinuities.}
Vehicles occasionally appear or disappear abruptly, partly reflecting temporal inconsistencies in street-view data~\cite{seo2026grounding}. Captures are spaced by distance rather than time, so adjacent views may be temporally distant when the capture vehicle slows down or stops. Noisy timestamps can lead to inconsistent sequences through filtering, and interpolation propagates these discontinuities into training videos. Conditioning on high-definition maps and explicit vehicle layouts or trajectories could improve temporal continuity and further support agent-specified vehicle interactions.

\end{document}